\ifx\XeTeXversion\undefined\pdfoutput=1\fi
\PassOptionsToPackage{table}{xcolor}
\documentclass[11pt]{article}

\usepackage[preprint]{acl}

\usepackage{times}
\usepackage{latexsym}
\usepackage[T1]{fontenc}
\usepackage[utf8]{inputenc}
\usepackage{microtype}
\usepackage{inconsolata}

\usepackage{amsmath,amssymb,amsthm,bm}
\usepackage{graphicx}
\usepackage{booktabs}
\usepackage{multirow}
\usepackage{array}
\usepackage{tabularx}
\usepackage{subcaption}
\usepackage{algorithm}
\usepackage{algpseudocode}
\usepackage{enumitem}
\usepackage{stfloats}
\usepackage{xurl}

\definecolor{LinkPurple}{HTML}{7A0066}
\newcommand{\LossSlice}{LossSlice}
\newcommand{\TightSpan}{Tight Span}
\newcommand{\SharePrefix}{SharePrefix}

\newcommand{\metricUp}{\nobreak\hspace{.22em}\ensuremath{\uparrow}}
\newcommand{\metricDown}{\nobreak\hspace{.22em}\ensuremath{\downarrow}}
\newcommand{\Tset}{\mathcal{T}}
\newcommand{\Aset}[1]{\mathcal{A}^{(#1)}}
\newcommand{\Aadm}{\mathcal{A}_{\mathrm{adm}}^{(B)}}
\newcommand{\Lp}{L_p}
\newcommand{\Lr}{L_r}

\newcommand{\etaimb}{\eta_{\mathrm{imb}}}

\newtheorem{theorem}{Theorem}

\definecolor{ProducerBlue}{HTML}{4E82B4}
\definecolor{ProducerFill}{HTML}{E2EEF9}
\definecolor{ExactGreen}{HTML}{52946F}
\definecolor{ExactFill}{HTML}{E3F2E9}
\definecolor{ReplayRed}{HTML}{C65546}
\definecolor{ReplayRow}{HTML}{FBF0EE}
\definecolor{NeutralSlate}{HTML}{223044}
\definecolor{ReferenceRow}{HTML}{F3F5F8}

\title{LossSlice: Decoupling Context Access from Token Updates in Shared-KV Transformers}

\author{%
  \textbf{Zhiyi Hong}\textsuperscript{1,2,\textasteriskcentered,\textdaggerdbl},\quad
  \textbf{Shilin Li}\textsuperscript{1,\textasteriskcentered},\quad
  \textbf{Shoukun Han}\textsuperscript{1,\textasteriskcentered},\quad
  \textbf{Yuyang Ding}\textsuperscript{1},\quad
  \textbf{Mingqing Yuan}\textsuperscript{1,2,\textdaggerdbl},\quad
  \textbf{Juntao Li}\textsuperscript{1,2,\textdagger}\\[4pt]
  \normalfont\textsuperscript{1}School of Computer Science and Technology, Soochow University\\[1pt]
  \normalfont\textsuperscript{2}Meta-Stone (Pinghu) Co., Ltd.\\[6pt]
  \normalfont\normalsize
  \begin{tabular}{@{}l@{}}
    \raisebox{-0.18em}{\includegraphics[height=0.95em]{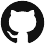}}\;\;Code:\;{\hypersetup{urlcolor=LinkPurple}\url{https://github.com/ACEEE-1222/LossSlice}}\\[2pt]
    \raisebox{-0.18em}{\includegraphics[height=0.95em]{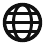}}\;\;Project:\;{\hypersetup{urlcolor=LinkPurple}\url{https://aceee-1222.github.io/LossSlice/}}
  \end{tabular}%
}

\begin{document}
\maketitle

\begingroup
\renewcommand\thefootnote{\textasteriskcentered}\footnotetext{Equal contribution.}%
\renewcommand\thefootnote{\textdagger}\footnotetext{Corresponding author: \texttt{ljt@suda.edu.cn}}%
\renewcommand\thefootnote{\textdaggerdbl}\footnotetext{Work completed during internships at Meta-Stone (Pinghu) Co., Ltd.}%
\endgroup
\setcounter{footnote}{0}

\begin{abstract}
In multi-turn agent training, short actions alternate with long tool outputs. Only 9--15\% of positions contribute to the loss in two agent corpora, yet later predictions can depend on the entire preceding context.
We show that retaining access to this context does not require updating every position at every layer.
In Shared-KV Transformers, upper layers can read keys and values (KV) computed by lower layers.
We introduce \LossSlice{}, which traces dependencies from supervised positions and distributes the remaining work across GPUs.
When upper layers read context solely through shared KV, \LossSlice{} preserves all parameter gradients while updating only supervised positions in those layers.
On Gemma-4-E4B, this speeds up three epochs of fine-tuning by $1.47\times$ on search and $1.37\times$ on coding over full training. It also accelerates online GRPO policy updates by $1.20\times$.
When upper layers also exchange local states, sensitivity to distant context persists even as the influence of local connections decays with distance.
On DeepSeek-V4.1-Flash, replaying one window removes 94\% of the post-tool prediction divergence caused by omitting local history and speeds up 32K LoRA updates by $1.54\times$ over full training.
Our results suggest that looped Transformers can add depth at low training cost by repeating read-only layers under sparse supervision.
\end{abstract}

\section{Introduction}
\label{sec:intro}

\begin{figure*}[t]
  \centering
  \includegraphics[width=\textwidth]{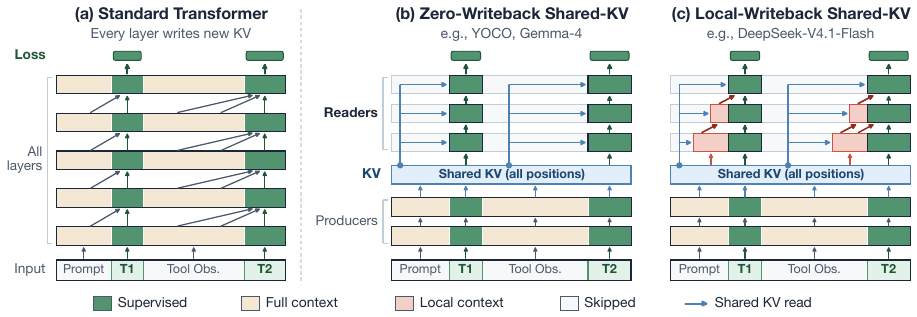}
  \caption{\textbf{Reading context without updating every position.} T1 and T2 denote supervised spans separated by a tool observation. \textbf{(a)} Standard Transformers recompute KV at every layer. \textbf{(b)} With zero writeback, readers can skip updates to observations while retaining access to their producer KV. \textbf{(c)} Local writeback introduces dependencies on nearby positions, bringing some observations back into reader computation.}
  \label{fig:arch_flow}
\end{figure*}

Consider a search agent that answers a question using a date buried in a long web page. During training, the answer contributes to the loss. The retrieved page does not, yet the model must learn to use the evidence it contains. Does learning from an observation require updating its representation at every layer?
This question arises throughout multi-turn agent training, where short actions alternate with long observations. Only 9--15\% of positions contribute to the loss in the search and coding corpora we study.

In a standard causal Transformer, each layer builds new keys and values (KV) from the previous layer's hidden states. Keeping an observation available to later predictions therefore requires updating its representation through successive layers.
Cross-layer KV sharing~\citep{sun2024yoco,ren2025sambay} lets upper \emph{reader} layers reuse KV computed by lower \emph{producer} layers (Figure~\ref{fig:arch_flow}).
A reader can therefore attend to the date without computing a new hidden state at its position. Gradients from the answer still flow through shared KV to the producers.
\emph{How much context a model reads need not determine how much context it updates.}

Two obstacles limit the savings. First, supervision is fragmented. Even the shortest contiguous span covering all supervised positions retains the intervening tool outputs, which occupy over half of each corpus.
Second, readers can pass information between positions. In DeepSeek-V4.1-Flash~\citep{deepseek2026v41}, sliding windows across 20 reader layers can propagate information over 2,540 positions. Which reader updates are necessary for exact training? When local dependencies extend across thousands of positions, how much of that history do we actually need to reconstruct?

We introduce \LossSlice{}, which traces dependencies backward from supervised positions to identify the updates each reader needs.
In Gemma-4-E4B~\citep{gemma4_2026}, readers use only producer KV for context, so \LossSlice{} can skip all unsupervised reader updates while preserving every parameter gradient.
For readers with local dependencies, the same planner supports exact execution and bounded replay~\citep{deepseek2026v41}. A differentiable All-to-All balances the remaining work across GPUs.

We find a gap between the theoretical reach of local dependencies and their influence on predictions.
On DeepSeek-V4.1-Flash, exact execution retains 79.3\% of reader updates despite only 15.1\% supervision. Replaying one window reduces this fraction to 26.2\% and recovers most of the prediction fidelity lost without replay.
This speeds up 32K LoRA updates by $1.54\times$ over full training. On Gemma-4-E4B, exact slicing accelerates search and coding fine-tuning by $1.47\times$ and $1.37\times$. Repeating Gemma's read-only layers costs just 15\% as much per extra pass as in full training.

\section{Preliminaries}
\label{sec:preliminaries}

\subsection{Multi-Turn Supervision}
\label{sec:sparse_supervision}

A multi-turn trajectory interleaves prompts, assistant turns, and tool outputs. In next-token prediction, position $i$ is \emph{supervised} if predicting token $i+1$ contributes to the loss. Maximal runs of supervised positions form \emph{supervised spans}. We call the unsupervised positions between spans \emph{internal gaps}.
Supervised positions account for 8.86\% of 254.3M tokens in OpenResearcher for search~\citep{li2026openresearcher} and 14.68\% of 275.9M in SWE-smith for code~\citep{yang2025swesmith}.

\subsection{Shared-KV Architectures}
\label{sec:shared_kv}

In a Shared-KV Transformer with $L$ layers, $\Lp$ producers compute KV for the full sequence. The remaining $\Lr=L-\Lp$ readers reuse this memory.
A reader \emph{accesses} a position when it uses that position's keys and values to compute another position's representation. It \emph{updates} a position when it computes a new hidden state there through attention and feed-forward transformations.
\emph{Writeback} occurs when a later reader uses this new state at another position.

In \emph{Class~I} (zero writeback, $w=0$), readers access observations through producer KV alone. In YOCO~\citep{sun2024yoco} and Gemma-4-E4B~\citep{gemma4_2026}, an observation thus remains accessible even if no reader updates it (Figure~\ref{fig:arch_flow}(b)).

\begin{figure*}[t]
  \centering
  \includegraphics[width=\textwidth]{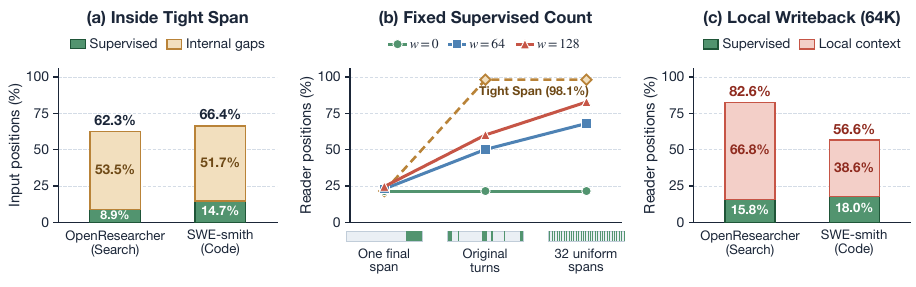}
  \caption{\textbf{Reader work depends on where supervision falls.} \textbf{(a)} Across both full corpora, internal gaps between turns account for over half of all tokens, dominating the positions retained by \TightSpan{}. \textbf{(b)} Holding inputs and supervised counts fixed across three layouts (green strips), zero writeback ($w=0$) stays at 21.6\% regardless of layout, whereas local writeback ($w \in \{64, 128\}$) expands as turns fragment. \textbf{(c)} On a 64K subset ($w=127$, 23 readers), search requires more active reader positions than code despite sparser supervision.}
  \label{fig:motivation}
\end{figure*}

In \emph{Class~II} (local writeback, $w>0$), readers also access states from the previous layer through sliding-window attention (SWA). Skipping an update can therefore remove a state needed by a nearby position (Figure~\ref{fig:arch_flow}(c)).
DeepSeek-V4.1-Flash~\citep{deepseek2026v41} uses a window of 128, including the current position. Its radius $w=127$ allows local dependencies to reach $dw$ positions back across $d$ layers.
DeepSeek reconstructs local KV by replaying the final prompt window at prefill and simulates this \emph{bounded replay} during post-training. We extend replay to multiple turns. The \emph{replay bound} $B$ limits how many positions we reconstruct before each supervised span.

\section{Motivation}
\label{sec:motivation}
\label{sec:fragmented_cost}

\subsection{Limits of Contiguous Slicing}
\label{sec:contiguous_limits}

If only the final answer is supervised, Class~I readers can skip the entire prompt. In multi-turn training, \emph{Suffix} starts at the first supervised position and \emph{\TightSpan{}} also stops at the last. Both retain every internal gap (Figure~\ref{fig:motivation}(a)). These gaps alone occupy 53.46\% of OpenResearcher and 51.68\% of SWE-smith. Even \TightSpan{} therefore keeps 62.32\% and 66.36\% of all positions, respectively.

\subsection{Gap Structure and Local Writeback}
\label{sec:gap_writeback}

Can two sequences with the same supervision density and total gap length require different amounts of reader work?
For each of eight 32K SWE-smith inputs, we hold the supervised count fixed and place supervision in one final span, the original turns, or 32 evenly spaced spans. The two multi-turn layouts share the same first and last supervised positions.

Figure~\ref{fig:motivation}(b) reports the median fraction of reader updates needed for exact execution on a controlled 7.32B model. With $w=0$, all layouts require only 21.6\% of updates. At $w=128$, spreading supervision over 32 spans raises this fraction from 60.1\% to 82.8\%. Each span requires nearby states, so splitting a long gap into short gaps can bring most of it back into computation.

The same effect appears in real 64K trajectories with 23 readers and $w=127$ (Figure~\ref{fig:motivation}(c)). Search has sparser supervision than code (15.8\% versus 18.0\%) but more spans per sequence (82.1 versus 54.8). Exact execution consequently retains 82.6\% of reader updates on search and 56.6\% on code.

Shared KV gives readers direct access to distant observations, yet exact execution can require reconstructing thousands of intermediate local states. How much does a prediction depend on those states?

\section{\LossSlice{}}
\label{sec:method}

\begin{figure*}[t]
  \centering
  \includegraphics[width=\textwidth]{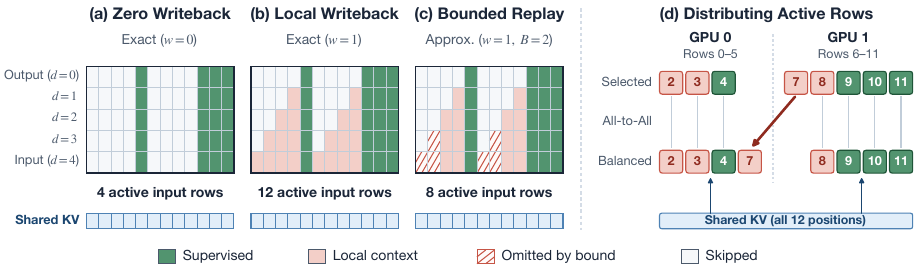}
  \caption{\textbf{Planning and distributing reader work.} \textbf{(a)} Four supervised positions suffice without writeback. \textbf{(b)} Four local layers expand the input to all 12 rows. \textbf{(c)} A replay bound of two excludes hatched rows. \textbf{(d)} An All-to-All distributes the eight remaining inputs evenly across two GPUs.}
  \label{fig:arch}
\end{figure*}

\LossSlice{} leaves the context available to each reader unchanged under exact execution. It changes which positions the reader updates.
As Figure~\ref{fig:arch} shows, producers process the complete sequence. A CPU planner traces dependencies backward from the supervised positions to identify the work required at each reader layer.

\subsection{Layer-wise Token Dependencies}
\label{sec:dependencies}

We represent each position by a row of the hidden-state matrix. Let $\Tset$ be the supervised positions among $N$ input positions, with density $\rho=|\Tset|/N$. Within each packed document, we count the length $g$ of each gap preceding a supervised span, including the prompt.
Let $\Aset{d}$ denote the active rows after tracing dependencies back through $d$ reader layers from the loss. Each local window extends a span leftward by up to $w$ positions within the document (Appendix~\ref{app:proof}). This gives
\begin{equation}
  \Aset{0} = \Tset,\quad |\Aset{d}| = |\Tset| + \sum_{g} \min(g, d w).
  \label{eq:active_rows_exact}
\end{equation}
Each gap contributes only the positions reachable through local writeback. Access through shared KV introduces no additional reader updates. For unequal radii, $dw$ becomes the sum of the last $d$ radii. At the producer--reader boundary, every gap with $g\leq\Lr w$ is filled, explaining the cost of short gaps in Section~\ref{sec:motivation}.

During the forward pass, layer $\ell=L-d+1$ maps $\Aset{d}$ to $\Aset{d-1}$. Only output rows need queries and feed-forward or MoE computation. The extra input rows in $\Aset{d}\setminus\Aset{d-1}$ supply local keys and values.

\subsection{Exact Computation Slicing}
\label{sec:exact_slicing}

In Class~I, $\Aset{d}=\Tset$ at every depth. \LossSlice{} gathers $H^{(\Lp)}_{\Tset}$ once and runs every reader on those rows. In Class~II, we also retain the local dependencies in Equation~\eqref{eq:active_rows_exact}.
Each query retains its original rotary position and its document, causal and window masks. We implement these masks using variable-length sequences in FlashAttention~\citep{dao2024flashattention2} and $128\times128$ block-sparse masks in FlexAttention~\citep{dong2024flexattention} (Appendix~\ref{app:engineering}).

Consider the date in the retrieved page. Its Class~I reader updates have no path to the loss, but the answer can still send gradients to the producers through the date's shared KV. In Class~II, exact slicing also preserves every local path to $\Tset$.
Thus the loss and all parameter gradients agree with Full in real arithmetic when the remaining operations are row-wise and routing is independent of discarded rows (Theorem~\ref{thm:exact} and Algorithm~\ref{alg:lossslice}, Appendix~\ref{app:proof}).

\subsection{Bounded Replay}
\label{sec:bounded_replay}

When local dependencies fill most gaps, we can cap the reconstruction at $B$ positions before each supervised span. Let $\Aadm$ contain $\Tset$ and these preceding positions within each document. Intersecting each expansion with $\Aadm$ gives the bounded plan in Figure~\ref{fig:arch}(c), with
\begin{equation}
  |\Aset{d}| = |\Tset| + \sum_{g} \min(g, d w, B),
  \label{eq:active_rows}
\end{equation}
recovering exact execution at $B=\infty$ and updating only $\Tset$ at $B=0$.
The replay budget limits how far local states are reconstructed while leaving the shared producer memory intact.
Once $dw\ge B$, earlier readers reuse the same indices. For $B=128$ and $w=127$, only the final two readers shrink the active set (Appendix~\ref{app:replay}). Section~\ref{sec:analysis_fidelity} measures the effect on predictions.

\subsection{Parallel Execution}
\label{sec:load_balancing}

Context parallelism~\citep{jacobs2023ulysses,liu2024ringattention} splits the $N$ input positions evenly, but the active rows can cluster on a few GPUs. We measure imbalance $\etaimb$ as the maximum active row count divided by the mean.
A differentiable All-to-All redistributes the sorted rows into contiguous chunks whose sizes differ by at most one (Figure~\ref{fig:arch}(d)). The exchange takes under 0.2\% of step time. Backpropagation inverts the permutation.

Class~I needs one exchange at the boundary. Class~II repeats it only when $|\Aset{d-1}|<|\Aset{d}|$. In MoE readers, skipping an update also eliminates its expert dispatches.

\section{Experiments}
\label{sec:exp}

\subsection{Experimental Setup}
\label{sec:exp_setup}

\paragraph{Models and tasks.}
We study two native Shared-KV models (Appendix~\ref{app:model_specs}).
We fine-tune Gemma-4-E4B-it~\citep{gemma4_2026} (Class~I) on OpenResearcher and SWE-smith, then evaluate on 830 BrowseComp-Plus questions~\citep{chen2025browsecompplus} and 500 SWE-bench Verified issues~\citep{jimenez2024swebench,chowdhury2024swebenchverified}.
For DeepSeek-V4.1-Flash-1214~\citep{deepseek2026v41} (Class~II), we freeze the 748B base and train 2.13B rank-8 LoRA parameters on OpenResearcher across 64 GPUs.
We also study controlled variants of Gemma, Qwen3-30B-A3B, Qwen3-32B~\citep{qwen3_2025} and GLM-4.5-Air~\citep{glm45_2025}.

\paragraph{Methods.}
All methods run the full producers and project only $\Tset$ to the vocabulary. Full updates every reader position. We compare against \TightSpan{} for supervised fine-tuning (SFT) on both native models and Suffix for GRPO and Class~I scaling.
In Class~II, Exact preserves all local dependencies. B128 limits replay to 128 positions per span.
We train in BF16 on RTX PRO 6000D GPUs. FP32 gradient errors for exact slicing stay within $3.15\times10^{-5}$ (Appendix Table~\ref{tab:app_gates}). Appendix~\ref{app:ds41_protocol} isolates the effects of changing matrix shapes on DeepSeek's BF16 gradients.

\begin{table}[!t]
\centering
{\footnotesize
\setlength{\tabcolsep}{3.5pt}
\renewcommand{\arraystretch}{1.08}
\begin{tabular}{llrcrr}
\toprule
\textbf{Task} & \textbf{Method} & Hrs\metricDown & Spd.\metricUp & NLL\metricDown & Score\metricUp\\
\midrule
Search & Base & --- & --- & 0.762 & 9.28\%\\
 & Full & 17.29 & $1.00\times$ & 0.659 & 19.28\%\\
 & \TightSpan{} & 16.91 & $1.02\times$ & 0.658 & 19.04\%\\
\rowcolor{ExactFill}
 & \LossSlice{} & 11.76 & \textbf{1.47}$\times$ & 0.656 & 19.28\%\\
\midrule
Code & Base & --- & --- & 0.762 & 12.40\%\\
 & Full & 18.67 & $1.00\times$ & 0.512 & 7.00\%\\
 & \TightSpan{} & 18.30 & $1.02\times$ & 0.512 & 9.60\%\\
\rowcolor{ExactFill}
 & \LossSlice{} & 13.64 & \textbf{1.37}$\times$ & 0.512 & 9.60\%\\
\bottomrule
\end{tabular}}
\caption{\textbf{Three epochs of SFT on native Gemma-4-E4B.} Total update hours and speedup over Full. Scores report BrowseComp-Plus accuracy and SWE-bench Verified resolution rate. Base precedes fine-tuning.}
\label{tab:e2e_gemma}
\end{table}

\begin{figure*}[!t]
  \centering
  \includegraphics[width=0.90\textwidth]{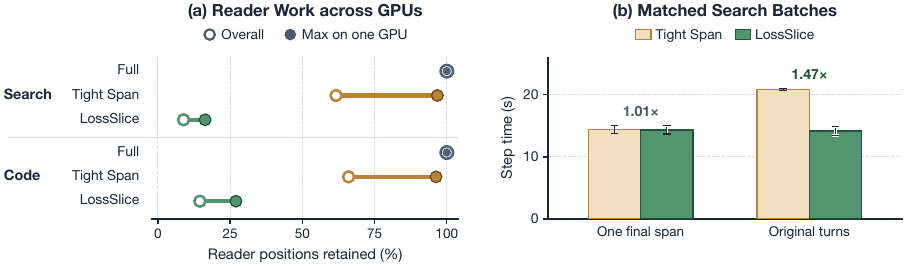}
  \caption{\textbf{Reader work and internal gaps on native Gemma-4-E4B.} \textbf{(a)} Overall retained reader fraction versus the highest per-GPU fraction across all 3,051 search and 3,510 coding steps. \textbf{(b)} Consolidating supervision into one final span on five matched 32K search batches removes the speedup over \TightSpan{}; whiskers show one sample SD.}
  \label{fig:reader_work}
\end{figure*}

\subsection{Supervised Fine-Tuning}
\label{sec:exp_sft}

Can we skip reader updates on tool outputs while retaining the benefits of full fine-tuning? We train all Gemma parameters for three epochs with identical initial weights, packed inputs and loss masks on eight data-parallel GPUs.
\LossSlice{} speeds up search and coding by $1.47\times$ and $1.37\times$ over Full (Table~\ref{tab:e2e_gemma}). Even over \TightSpan{}, the gains are $1.44\times$ and $1.34\times$, saving 5.15 and 4.67 hours of training.

\paragraph{Why trimming both ends saves so little.}
On search, \TightSpan{} drops 38.3\% of reader positions but speeds up training by only $1.02\times$.
The location of the gaps explains the discrepancy. A trajectory with a short prompt and widely separated actions keeps nearly every reader position under \TightSpan{}. Each data-parallel step waits for the busiest GPU, which retains 96.7\% of its positions on average (Figure~\ref{fig:reader_work}(a)). Skipping internal gaps brings that maximum down to 16.4\% on search and from 96.3\% to 27.0\% on code.

\begin{table*}[!t]
\centering
{\footnotesize
\setlength{\tabcolsep}{8.15pt}
\renewcommand{\arraystretch}{1.13}
\newcommand{\sftPair}[2]{#1$\times$ / #2$\times$}
\newcommand{\sftExact}[2]{\cellcolor{ExactFill}\sftPair{#1}{#2}}
\newcommand{\sftReplay}[2]{\cellcolor{ReplayRow}\sftPair{#1}{#2}}
\begin{tabular}{llccccc}
\toprule
 & & & & \textbf{Class I speedup}\metricUp & \multicolumn{2}{c}{\textbf{Class II speedup}\metricUp} \\
\cmidrule(lr){5-5}\cmidrule(lr){6-7}
\textbf{Backbone} & \textbf{Task} & CP & Context & \LossSlice{} & Exact & B128 \\
\midrule
Qwen3-30B-A3B & Code & 8 & 32K / 64K & \sftExact{1.42}{1.51} & \sftPair{1.02}{1.15} & \sftReplay{1.29}{1.45}\\
 & Search & 8 & 32K / 64K & \sftExact{1.41}{1.53} & \sftPair{0.99}{0.96} & \sftReplay{1.37}{1.43}\\
\addlinespace[2pt]
Qwen3-32B & Code & 8 & 32K / 64K & \sftExact{1.28}{1.45} & \sftPair{1.00}{1.08} & \sftReplay{1.25}{1.39}\\
 & Code & 16 & 64K / 128K & \sftExact{1.30}{1.48} & \sftPair{1.06}{1.35} & \sftReplay{1.32}{1.56}\\
\addlinespace[2pt]
GLM-4.5-Air (106B) & Code & 8 & 32K / 64K & \sftExact{1.23}{1.33} & \sftPair{1.00}{1.04} & \sftReplay{1.14}{1.26}\\
 & Search & 8 & 64K / 128K & \sftExact{1.38}{1.56} & \sftPair{0.97}{0.94} & \sftReplay{1.30}{1.45}\\
\bottomrule
\end{tabular}}
\caption{\textbf{SFT step speedups on controlled models.} Each pair follows the two context lengths in its row. All speedups use Full with the same model, attention layout and context parallelism (CP). B128 limits local history to 128 positions.}
\label{tab:scaling_sft}
\end{table*}

\paragraph{Isolating the effect of internal gaps.}
We move supervision to one final span on five 32K search batches, keeping the inputs and supervised counts fixed. This removes all internal gaps, so \TightSpan{} and \LossSlice{} now update identical positions.
\TightSpan{} falls from 20.83 to 14.45 seconds per step. \LossSlice{} changes by less than 0.2 seconds, narrowing its advantage from $1.47\times$ to $1.01\times$ (Figure~\ref{fig:reader_work}(b)).

\paragraph{Task performance.}
Validation NLL differs by at most 0.003 across methods after each epoch. After three epochs, \LossSlice{} matches Full's 19.28\% search accuracy and \TightSpan{}'s 9.60\% resolution rate on code (Appendix~\ref{app:gemma} and Table~\ref{tab:paired}).

\subsection{Reinforcement Learning}
\label{sec:exp_rl}

In online reinforcement learning (RL), the policy generates its own training data, so the fraction of supervised positions can change at every step. In systems with separate rollout and training pools~\citep{fu2025areal}, a faster learner can process more trajectories on the same training GPUs. We therefore measure both learner time and the time per online iteration.

\paragraph{Online GRPO.}
We run 64 steps of GRPO~\citep{shao2024deepseekmath} on Gemma with veRL~\citep{sheng2025hybridflow} and SGLang~\citep{zheng2024sglang} sharing eight GPUs. Each policy generates 128 trajectories per step.
As responses lengthen, $\rho$ rises from 14.8\% to 32.0\% between steps 16 and 64, leaving fewer rows to skip.
Over steps 21--64 on one host, \LossSlice{} speeds up policy updates by $1.20\times$ and the learner, including old and reference policy scoring, by $1.19\times$.
Waiting for rollouts takes nearly half the iteration under Full, limiting iteration speedup to $1.06\times$. At step~64, \LossSlice{} scores 18.67\% on BrowseComp-Plus, within 1.5 points of both baselines (Appendix Figure~\ref{fig:online_grpo}).

\paragraph{Multiple updates per batch.}
To isolate learner cost, we replay fixed coding trajectories on controlled 30B and 106B Class~I models at 32K--64K. Learner speedups range from $1.26\times$ to $1.34\times$ with one policy update per batch and from $1.22\times$ to $1.27\times$ with four. At 106B and 64K, the updates account for 95 of the 109 seconds saved (Appendix~\ref{app:frozen_rl}).

\subsection{Scaling Across Models and Context Lengths}
\label{sec:exp_scaling}

We vary the reader architecture on the same 30B--106B backbones to test how the savings scale with context length (Table~\ref{tab:scaling_sft}).
Class~I speedups rise with length in every pair, reaching $1.56\times$ on 106B search at 128K. Adding local writeback leaves Exact with 81.7\% of reader updates and makes it slower than Full ($0.94\times$). B128 reduces the fraction to 22.8\% and restores a $1.45\times$ speedup.

\paragraph{Balancing reader work.}
\label{sec:analysis_systems}
With eight context-parallel GPUs, the busiest rank holds up to $4.65\times$ the mean number of active rows. Redistributing these rows reduces Class~I step time by 1.1\%--7.6\% across all 12 settings (Appendix Table~\ref{tab:scaling_ablation}).

\begin{table}[!t]
\centering
{\footnotesize
\setlength{\tabcolsep}{3.0pt}
\renewcommand{\arraystretch}{1.08}
\begin{tabular}{lrrrrr}
\toprule
\textbf{Method} & s/step\metricDown & Spd.\metricUp & Rows\metricDown & GiB\metricDown & NLL\metricDown\\
\midrule
Full & 9.89 & $1.00\times$ & 100.0\% & 71.4 & 0.6380\\
\TightSpan{} & 9.88 & $1.00\times$ & 98.1\% & 71.6 & 0.6380\\
Exact & 9.02 & $1.10\times$ & 79.3\% & 71.6 & 0.6379\\
\addlinespace[2.5pt]
B0 & 5.86 & $1.69\times$ & 15.1\% & 66.1 & 0.6386\\
\rowcolor{ReplayRow}
B128 & 6.40 & \textbf{1.54}$\times$ & 26.2\% & 66.0 & 0.6380\\
B256 & 6.92 & $1.43\times$ & 35.7\% & 66.2 & 0.6381\\
\bottomrule
\end{tabular}}
\caption{\textbf{Native DeepSeek-V4.1-Flash at 32K on 64 GPUs.} Steady-state timing over 48 paired OpenResearcher LoRA updates (50 total; CP16, EP32). Rows show retained reader positions (and upper-layer cross-node EP dispatch share). NLL is measured with full history on 16 held-out trajectories (initial NLL 0.8472).}
\label{tab:ds41_native}
\end{table}

\subsection{Local Writeback in DeepSeek-V4.1-Flash}
\label{sec:exp_ds41}

\paragraph{The cost of exact local dependencies.}
How much work can we skip in a native model with local writeback? In our 32K search batches, only 15.1\% of positions are supervised, spread across 32.4 spans per trajectory on average. Each span can pull in up to 2,540 preceding positions across 20 readers. Exact therefore retains 79.3\% of reader updates and achieves $1.10\times$ speedup. \TightSpan{} also preserves local dependencies around its contiguous span and retains 98.1\% of updates (Table~\ref{tab:ds41_native}).

\paragraph{Bounding local replay.}
Replaying one window reduces reader updates to 26.2\% and cuts cross-node token--expert dispatches in the readers by 73.8\%. Each step takes 6.40 seconds instead of 9.89, a $1.54\times$ speedup over both Full and \TightSpan{}. B128 saves 5.4~GiB per GPU and matches Full's validation NLL of 0.6380 with full history.
Across 15 runs from 8K to 96K, B128 beats Full on all 110 paired steady steps. Speedups per run range from $1.21\times$ to $1.72\times$ (Appendix~\ref{app:ds41_sweep}).

Why does replaying 128 positions work well when exact dependencies extend across 2,540?

\begin{figure*}[!t]
  \centering
  \includegraphics[width=\textwidth]{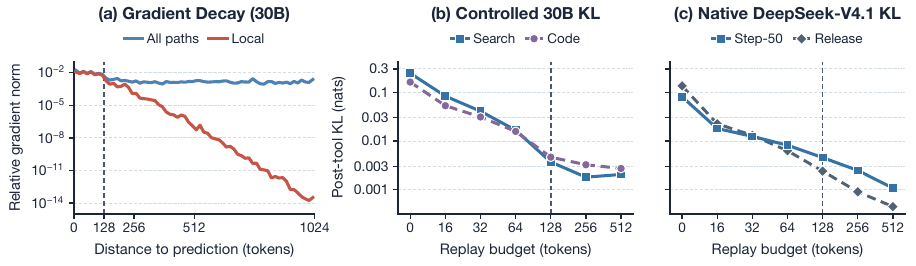}
  \caption{\textbf{Effective range of local writeback across controlled and native models.} \textbf{(a)} On controlled Qwen3-30B-A3B, the local gradient decays rapidly beyond one window while the all-path gradient persists. \textbf{(b)} Replaying one window removes over 97\% of post-tool KL on controlled 30B at Step-50 Exact. \textbf{(c)} On native DeepSeek-V4.1-Flash against Full, the first window removes 98.2\% of zero-replay KL at release and 94.3\% after fine-tuning. Dashed lines mark 128 tokens.}
  \label{fig:local_writeback}
\end{figure*}

\section{Analysis}
\label{sec:analysis}

\subsection{How Readers Use Distant Context}
\label{sec:analysis_paths}

A reader can look up a distant observation directly in shared KV. Does it also need that information to travel from window to window?
Suppose the date on the retrieved page lies 1,000 positions before the answer. A single attention operation can read it from shared KV. Reaching the answer through local writeback alone takes at least eight layers of radius 127.

We isolate these paths on controlled Qwen3-30B-A3B, where 24 readers span 3,048 positions. At initialization, we measure the gradient of the first post-tool loss with respect to the preceding 1,024 producer states. We first use both paths. To isolate local writeback, we keep shared KV in the forward pass but block its gradient in the backward pass.

Over eight trajectories, positions beyond 128 account for 14.4\% of the squared gradient norm with both paths open and only 0.83\% with local writeback alone. Figure~\ref{fig:local_writeback}(a) shows that the loss remains sensitive to distant states as the local gradient fades.

We see the same separation on all 16 held-out DeepSeek trajectories. For the first prediction after an early tool return, the corresponding shares are 21.3\% and 8.8\% at release. After fine-tuning, the separation persists near the end of 32K inputs (Appendix Figure~\ref{fig:app_ds41_native}(b)). This separation suggests that readers can rely on nearby states for local interactions while accessing distant observations through shared KV.

\begin{table}[!b]
\centering
{\footnotesize
\setlength{\tabcolsep}{4.52pt}
\renewcommand{\arraystretch}{1.10}
\begin{tabular}{lrrrr}
\toprule
& & \multicolumn{2}{c}{\textbf{Post-tool KL}\metricDown} & \\
\cmidrule(lr){3-4}
\textbf{Replay} & Hours\metricDown & Truncation & Training & Correct\metricUp\\
\midrule
Exact & 15.35 & 0 & 0 & 160/830\\
\rowcolor{ReplayRow}
B128 & 12.50 & 0.00067 & 0.01038 & 151/830\\
B32 & 12.24 & 0.00492 & 0.01530 & 169/830\\
B0 & 12.00 & 0.02457 & 0.02157 & 174/830\\
\bottomrule
\end{tabular}}
\caption{\textbf{Three search epochs on controlled Class~II Gemma.} Truncation KL compares bounded versus exact execution per checkpoint; Training KL compares full-history predictions against Exact. Correct counts BrowseComp-Plus answers; Appendix Table~\ref{tab:paired} gives paired comparisons.}
\label{tab:analysis_replay}
\end{table}

\subsection{Replaying One Window}
\label{sec:analysis_fidelity}
\label{sec:analysis_training}

At the first supervised position after a long tool output, B0 leaves the reader with no preceding local states. B128 restores all 127 direct neighbors. Replaying more history can affect the prediction only through changes to those neighbors' representations.

We vary the replay budget at fixed weights. At the first four supervised positions after each tool return, we measure \emph{truncation KL}, the divergence from full-history predictions to those with bounded replay. On controlled Qwen3-30B-A3B, the first window removes over 97\% of B0's truncation KL on both search and code (Figure~\ref{fig:local_writeback}(b)).
Across 494 tool returns on DeepSeek, the first window removes 98.2\% at release and 94.3\% after fine-tuning. A second window removes only another 1.1\% and 2.6\% of the original divergence, respectively (Figure~\ref{fig:local_writeback}(c)).

These diminishing returns mirror the gradient decay in Figure~\ref{fig:local_writeback}(a). Readers can access distant context without reconstructing distant local states.

\paragraph{Training cost and prediction fidelity.}
How does replay affect what the model learns? We train a model at each budget and evaluate all models with full history. We measure \emph{training KL} from the Exact checkpoint's predictions to each model's predictions.

On DeepSeek, the two windows cost nearly the same to reconstruct. Restoring the direct neighbors adds 0.55 seconds per step and reduces training KL by 54.7\%. Extending their history costs another 0.52 seconds for a further reduction of just 4.4\%.
B128 thus retains 82.7\% of B0's time savings over Exact (Appendix~\ref{app:ds41_fidelity}). Over three search epochs on controlled Class~II Gemma, B128 likewise retains 85.2\% of the savings and more than halves training KL relative to B0 (Table~\ref{tab:analysis_replay}).

\begin{figure}[!t]
  \centering
  \includegraphics[width=\columnwidth]{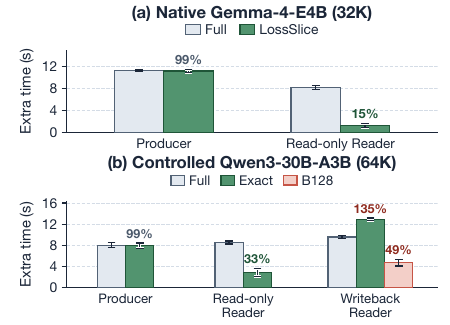}
  \caption{\textbf{Extra step time per pass on search.} Half the increase from one to three passes; percentages are relative to Full, and whiskers show one sample SD.}
  \label{fig:loop_cost}
\end{figure}

\subsection{Where to Add Depth in Looped Transformers}
\label{sec:loops}

If readers can access the same context repeatedly without updating every position, how expensive is another reader pass?
GLM-5.4~\citep{zai2026glm54} reuses first-pass sparse KV with a separate local window. MiMiMo~\citep{zeng2026looped} repeats a 22-layer block of its self-decoder before supplying KV to the cross-decoder.
To isolate the cost of loop placement, we repeat either the producer or the reader block with tied weights and reuse producer KV across reader passes (Figure~\ref{fig:loop_cost}).

\paragraph{Repeating read-only readers.}
On Gemma-4-E4B at 32K, each extra reader pass updates only supervised positions. Under \LossSlice{}, it costs 1.23 seconds, just 15\% of the 8.16 seconds under Full. Tripling reader passes raises the speedup over \TightSpan{} from $1.47\times$ to $2.23\times$. Tripling producer passes reduces it to $1.18\times$ because each pass updates every position (Appendix Table~\ref{tab:gemma_loops}).

\paragraph{Repeating readers with local writeback.}
Local dependencies expand across passes. On controlled 30B at 64K, tripling reader passes raises the fraction of updates retained by Exact from 81\% to 94\%. An extra pass then costs 12.95 seconds, exceeding Full's 9.58. B128 limits this cost to 4.68 seconds.

Loop placement determines how the cost of added depth scales with supervision density. Every producer pass rebuilds the context at all positions. A read-only reader can revisit that same context on each pass while updating only supervised positions.

\section{Related Work}
\label{sec:related}

\paragraph{Cross-layer KV sharing and replay.}
YOCO, SambaY, Gemma-4, and HySparse2 reuse producer KV across readers~\citep{sun2024yoco,ren2025sambay,gemma4_2026,wei2026hysparse2}, and looped models reuse states across passes~\citep{zeng2026looped,zai2026glm54}.
DeepSeek-V4.1-Flash replays the prompt tail to rebuild local KV and simulates this in post-training~\citep{deepseek2026v41}.
We extend this direction to non-contiguous multi-turn supervision with layer-wise dependency planning, distributed execution on native DeepSeek-V4.1-Flash, gradient-path analysis, and loop placement.

\paragraph{Selective post-training computation.}
NarrowBERT's SparseQueries updates only masked tokens in upper encoder layers~\citep{li2023narrowbert}.
We target causal Shared-KV post-training, preserving full gradients across both classes while balancing context-parallel skew~\citep{jacobs2023ulysses,liu2024ringattention}.
Packing removes padding~\citep{krell2022sequencepacking}, Tree Training~\citep{wang2025treetraining} shares prefixes across trajectory branches, and PrefixFlow~\citep{li2026prefixflow} across rollouts; \LossSlice{} skips divergent tool outputs and composes with prefix sharing (Appendix~\ref{app:prefix}).

\section{Conclusion}
\label{sec:conclusion}

An observation can be essential to a prediction even when its upper-layer updates are unnecessary. \LossSlice{} exploits this property of Shared-KV Transformers to align reader computation with sparse supervision.
Without writeback, readers can update only supervised positions and preserve all parameter gradients. With local writeback, exact dependencies can span thousands of positions, yet replaying one window recovers most of the prediction fidelity lost without replay.

The cost of post-training depends both on how much context a model can access and on how extensively it must update that context. Architectures that preserve access to long histories while limiting the propagation of local updates offer a promising direction for scaling context length and depth under sparse supervision.

% \section*{Limitations}

% We evaluate \LossSlice{} on text-based search and coding tasks. For agents that navigate graphical interfaces, an open question is how the number of tokens per screenshot affects training speedups when the sequence of actions stays fixed.

% The optimal replay budget may also vary with the local attention window, reader depth, and supervision layout. Adapting the replay budget to individual trajectories could further improve the trade-off between training efficiency and prediction fidelity.

\section*{Acknowledgments}

This work was supported by the National Natural Science Foundation of China (NSFC No.\ 62622608 and 62576232).

\bibliography{reference}

\clearpage
\appendix
\section{Exact Slicing and Execution}
\label{app:theory}
\subsection{Which rows are necessary?}
\label{app:proof}

We number reader layers in reverse, so a layer at depth $d$ consumes $\Aset{d}$ and produces $\Aset{d-1}$. Write $w_d$ for the number of preceding reader positions accessible in that layer, excluding the current position. An attention window on \emph{producer} KV does not contribute to $w_d$.

\paragraph{Counting rows.}
Consider a supervised span starting at position $i$ after a gap of length $g$. Its left edge can move back by at most $w_1$ positions in the final layer. After $d$ layers it reaches $r_d=\sum_{j=1}^d w_j$ positions back, clipped at the document boundary. Each window contains every intermediate position, so the expansion leaves no holes. Within the gap, the nearest supervised position to the right gives the largest possible reach. Each gap therefore contributes $\min(g,r_d)$ distinct rows. The leading prompt counts as a gap, and a trailing unsupervised suffix contributes nothing.
Intersecting each expansion with $\Aadm$ clips the contribution to $\min(g,r_d,B)$. Summing over disjoint gaps and adding $|\Tset|$ gives Equations~\eqref{eq:active_rows_exact} and~\eqref{eq:active_rows} for constant $w_d=w$.

\begin{theorem}[Exact slicing]
\label{thm:exact}
Suppose that the loss depends only on the supervised outputs, and the reader dependencies consist of masked producer KV, the specified local windows and otherwise row-wise operations. With matched inputs, weights, positions, masks and randomness, \LossSlice{} with $B=\infty$ preserves the loss and all parameter gradients in real arithmetic.
\end{theorem}

\begin{proof}
Let $H$ denote the producer output and $S$ the collection of shared keys and values. Both executions compute the same $(H,S)$ on the full input. At the first reader, the gathered input agrees with the corresponding rows of $H$. Assume agreement at depth $d$. For each output in $\Aset{d-1}$, the planner retains its residual input and every required local key and value in $\Aset{d}$. The query reads the same masked subset of $S$ with the same positions. Thus the output agrees at depth $d-1$. Induction reaches all supervised outputs at $d=0$.

The two executions evaluate the same subgraph feeding the loss. Reversing that subgraph gives the same adjoints on every retained edge. In particular, treating $H$ and $S$ as separate boundary outputs, the direct adjoint of $H$ is zero outside $\Aset{\Lr}$, while the adjoint of $S$ can extend to unsupervised positions. For producer parameters $\theta$, the chain rule gives
\[
 \nabla_\theta\mathcal L =
 (D_\theta H)^\top\bar H + (D_\theta S)^\top\bar S .
\]
Gathering $H$ restricts the first term only. Both terms are accumulated through the original producer graph, including when $S$ is computed from $H$. The same reverse traversal preserves the reader parameter gradients.
\end{proof}

\begin{algorithm}[t]
\caption{LossSlice for a packed input}
\label{alg:lossslice}
\footnotesize
\begin{algorithmic}[1]
\Require Input $x$, supervised rows $\Tset$, radii $w_d$, bound $B$
\State $\Aset{0}\gets\Tset$, \quad $\Aadm\gets\textsc{Expand}(\Tset,B)$
\For{$d=1,\ldots,\Lr$}
  \State $\Aset{d}\gets\textsc{Expand}(\Aset{d-1},w_d)\cap\Aadm$
\EndFor
\State $(H,S)\gets\textsc{Producers}(x)$
\State $U\gets\textsc{Distribute}(H,\Aset{\Lr})$
\For{$d=\Lr,\ldots,1$}
  \State $Q\gets\textsc{Distribute}(U,\Aset{d-1})$
  \State $U\gets\textsc{Reader}_d(Q,U,S)$
\EndFor
\State Compute loss on $U$ at original positions $\Tset$
\State Backpropagate through readers, exchanges and $(H,S)$
\end{algorithmic}
\end{algorithm}

\subsection{Implementation}
\label{app:engineering}

In Algorithm~\ref{alg:lossslice}, \textsc{Expand} includes each row and up to the specified number of preceding rows in its document. \textsc{Distribute} selects rows and assigns equal-sized contiguous chunks of the sorted indices to context-parallel ranks, with at most one row of rounding. If the assignment is unchanged, it reuses the input. The backward pass inverts the permutation and scatters gradients to the source rows.

The reader uses $Q$ for query and residual inputs, $U$ for any local KV projections and $S$ for shared attention. It retains the original model's attention masks and branch combination. We build $M=128$ block-sparse tables for FlexAttention using document offsets and original positions, and pass variable-length ranges to FlashAttention. We align key starts to 64 positions for Gemma's windowed attention and mask the extra keys. Checkpointing one layer at a time and chunking the vocabulary projection limit temporary memory.

\subsection{Numerical checks}
\label{app:gates}

\begin{table}[t]
\centering
{\scriptsize
\setlength{\tabcolsep}{2pt}
\renewcommand{\arraystretch}{1.14}
\begin{tabular*}{\linewidth}{@{\extracolsep{\fill}}llrr@{}}
\toprule
\textbf{Model} & \textbf{Class} & $|\Delta \mathcal L|$\metricDown & \textbf{Rel. gradient error}\metricDown\\
\midrule
Gemma-4 & I & 0 & $9.75\times10^{-7}$\\
Qwen3-30B & I & 0 & $8.19\times10^{-7}$\\
Qwen3-30B & II & 0 & $3.92\times10^{-6}$\\
Qwen3-32B & I, II & $\leq9.54\times10^{-7}$ & $\leq4.35\times10^{-6}$\\
GLM 106B & I & 0 & $3.79\times10^{-10}$\\
GLM 106B & II & 0 & $3.15\times10^{-5}$\\
\bottomrule
\end{tabular*}}
\caption{\textbf{FP32 checks against Full.} We compare the loss and relative $L_2$ difference across all parameter gradients on fixed inputs. The dense 32B row gives maxima over both classes.}
\label{tab:app_gates}
\end{table}

Table~\ref{tab:app_gates} uses 3,028 positions on Gemma, 2,792 on Qwen3 and 256 on GLM. The checks found no missing gradients. For BF16 we also ran Full twice from identical weights on a single Gemma batch. The relative gradient difference over 623 tensors was 0.71\% between repeats and 0.99\% between Full and \LossSlice{}.
On the controlled Gemma with local writeback, the corresponding differences were 0.61\% and 1.24\%. B128 gave 4.25\% and B0 gave 29.00\%. Bounding the history changes the graph itself.

For MoE models, the theorem assumes that routing decisions for retained rows are independent of discarded rows. Expert capacity limits and auxiliary objectives over all rows would violate the assumptions unless accounted for explicitly. In finite precision, even a small change to a router input can switch experts. A repeated-reader control in Appendix~\ref{app:loops} illustrates this sensitivity.

\section{Models and Scaling Measurements}
\label{app:scaling_tables}

\subsection{Architecture and training}
\label{app:model_specs}

\begin{table}[t]
\centering
{\scriptsize
\setlength{\tabcolsep}{1.5pt}
\renewcommand{\arraystretch}{1.10}
\begin{tabular*}{\linewidth}{@{\extracolsep{\fill}}lccl@{}}
\toprule
\textbf{Model} & \textbf{Class} & $\Lp{+}\Lr$ & \textbf{Parallelism}\\
\midrule
Gemma-4-E4B & I$^\dagger$, II & $24{+}18$ & DP 8\\
DeepSeek-V4.1-Flash & II$^\dagger$ & $20{+}20$ & CP 8--32, EP 32 or 64\\
Qwen3-30B-A3B & I, II & $24{+}24$ & CP 8, EP 8\\
Qwen3-32B & I, II & $32{+}32$ & CP 8 or 16\\
GLM-4.5-Air & I, II & $23{+}23$ & DP 3, CP 8, EP 8\\
\bottomrule
\end{tabular*}}
\caption{\textbf{Models and parallelism.} $^\dagger$Native Shared-KV models (Class~I Gemma-4-E4B and Class~II DeepSeek-V4.1-Flash, 748B total with 2.13B LoRA on 64 GPUs). All other variants use controlled attention layouts. DP, CP, and EP denote data, context, and expert parallelism.}
\label{tab:exp_models}
\end{table}

Tables~\ref{tab:exp_models} and~\ref{tab:app_models} describe the parallel configurations and backbones. In native Gemma-4-E4B, each reader uses the producer cache matching its attention type. The controlled Class~II model keeps the 24 producers and three global readers intact. Each of the other 15 readers gains a second attention branch over its own input with radius 127. We initialize local KV projections and normalization from the shared source. The two attention outputs are summed and divided by $\sqrt{2}$. Replacing the shared path entirely raised initial validation NLL to 7.97. Preserving both paths yielded 0.903. All four training budgets start from this same two-branch initialization.

\begin{table*}[!b]
\centering
{\footnotesize
\setlength{\tabcolsep}{2pt}
\renewcommand{\arraystretch}{1.12}
\begin{tabular*}{\textwidth}{@{\extracolsep{\fill}}lcccc@{}}
\toprule
\textbf{Property} & \textbf{Gemma-4-E4B} & \textbf{Qwen3-30B-A3B} & \textbf{Qwen3-32B} & \textbf{GLM-4.5-Air}\\
\midrule
Producer / reader layers & 24 / 18 & 24 / 24 & 32 / 32 & 23 / 23\\
Hidden size & 2,560 & 2,048 & 5,120 & 4,096\\
Query / KV heads & 8 / 2 & 32 / 4 & 64 / 8 & 96 / 8\\
Head dimension & 256 or 512 & 128 & 128 & 128\\
Feed-forward layers & Dense & 8 of 128 experts & Dense & 8 of 128 + shared\\
Class I shared sources & By attention type & 7, 15, 23 & 10, 21, 31 & 7, 15, 22\\
Class II shared sources & By attention type & 23 & 31 & 22\\
Original context limit & 131,072 & 32,768 & 32,768 & 131,072\\
\bottomrule
\end{tabular*}}
\caption{\textbf{Backbone configurations.} Producer sources are zero-indexed. In Gemma, head dimensions are 256 for windowed attention and 512 for global attention. The longer Qwen3 inputs measure execution cost beyond the original context limit.}
\label{tab:app_models}
\end{table*}

The larger models start from released weights with modified attention connections. Class~I reads shared KV from three depths. Class~II uses the final producer cache and reader-local windows of width 128. Because the two layouts use different shared sources, each speedup uses the Full baseline for that same layout. The 30B and 106B models use expert parallelism over eight ranks. The 106B setup also uses three data-parallel replicas, each processing a separate packed sequence, with non-expert parameters sharded across all 24 GPUs. All controlled 30B--106B scaling runs use BF16 computation with sharded FP32 master weights and gradients and GPU-resident BF16 AdamW moments (\texttt{CompactAdamW}).

\subsection{Timing and memory}
\label{app:sft_full_tables}

\begin{table*}[!t]
\centering
{\scriptsize
\setlength{\tabcolsep}{8.4pt}
\renewcommand{\arraystretch}{1.08}
\newcommand{\sftPair}[2]{#1$\times$ / #2$\times$}
\newcommand{\sftExact}[2]{\cellcolor{ExactFill}\textbf{\sftPair{#1}{#2}}}
\newcommand{\sftReplay}[2]{\cellcolor{ReplayRow}\textbf{\sftPair{#1}{#2}}}
\begin{tabular}{cl*{6}{c}}
\toprule
\multicolumn{2}{l}{\textbf{Speedup}\metricUp} & \multicolumn{2}{c}{\textbf{Qwen3-30B-A3B}}
   & \multicolumn{2}{c}{\textbf{Qwen3-32B (dense)}}
   & \multicolumn{2}{c}{\textbf{GLM-4.5-Air (106B)}} \\
\cmidrule(lr){3-4}\cmidrule(lr){5-6}\cmidrule(lr){7-8}
 & & Code, CP=8 & Search, CP=8 & Code, CP=8 & Code, CP=16 & Code, CP=8 & Search, CP=8 \\
\textbf{Class} & \textbf{Method}
 & 32K / 64K & 32K / 64K & 32K / 64K & 64K / 128K & 32K / 64K & 64K / 128K \\
\midrule
\multirow{4}{*}{\textbf{I}}
 & Full & \sftPair{1.00}{1.00} & \sftPair{1.00}{1.00} & \sftPair{1.00}{1.00} & \sftPair{1.00}{1.00} & \sftPair{1.00}{1.00} & \sftPair{1.00}{1.00} \\
 & Suffix & \sftPair{0.96}{0.89} & \sftPair{0.91}{0.88} & \sftPair{0.93}{0.87} & \sftPair{0.91}{0.85} & \sftPair{0.95}{0.91} & \sftPair{0.89}{0.85} \\
 & In-place & \sftPair{1.31}{1.45} & \sftPair{1.39}{1.48} & \sftPair{1.19}{1.35} & \sftPair{1.20}{1.40} & \sftPair{1.19}{1.29} & \sftPair{1.33}{1.54} \\
 & \cellcolor{ExactFill}\textbf{\LossSlice{}} & \sftExact{1.42}{1.51} & \sftExact{1.41}{1.53} & \sftExact{1.28}{1.45} & \sftExact{1.30}{1.48} & \sftExact{1.23}{1.33} & \sftExact{1.38}{1.56} \\
\midrule
\multirow{4}{*}{\textbf{II}}
 & Full & \sftPair{1.00}{1.00} & \sftPair{1.00}{1.00} & \sftPair{1.00}{1.00} & \sftPair{1.00}{1.00} & \sftPair{1.00}{1.00} & \sftPair{1.00}{1.00} \\
 & Exact & \sftPair{1.02}{1.15} & \sftPair{0.99}{0.96} & \sftPair{1.00}{1.08} & \sftPair{1.06}{1.35} & \sftPair{1.00}{1.04} & \sftPair{0.97}{0.94} \\
 & \cellcolor{ReplayRow}\textbf{B128} & \sftReplay{1.29}{1.45} & \sftReplay{1.37}{1.43} & \sftReplay{1.25}{1.39} & \sftReplay{1.32}{1.56} & \sftReplay{1.14}{1.26} & \sftReplay{1.30}{1.45} \\
 & B256 & \sftPair{1.21}{1.37} & \sftPair{1.28}{1.33} & \sftPair{1.19}{1.31} & \sftPair{1.25}{1.52} & \sftPair{1.13}{1.21} & \sftPair{1.23}{1.34} \\
\bottomrule
\end{tabular}
}
\caption{\textbf{Full set of SFT comparisons on controlled models.} Each pair follows the context lengths above it, relative to Full within the same class. Class~I compares in-place slicing with balanced execution. Class~II compares exact slicing with two approximate replay budgets. Table~\ref{tab:abs_scaling} gives absolute timings.}
\label{tab:scaling_ablation}
\end{table*}

\begin{table*}[!t]
\centering
{\scriptsize
\setlength{\tabcolsep}{1.45pt}
\renewcommand{\arraystretch}{1.08}
\begin{tabular*}{\textwidth}{@{\extracolsep{\fill}}llrc*{4}{c}rrrr@{}}
\toprule
\multicolumn{4}{l}{\textbf{Class I}} & \multicolumn{4}{c}{\textbf{Step time (s)}\metricDown} & \multicolumn{4}{c}{\textbf{Peak memory (GiB)}\metricDown}\\
\cmidrule(lr){5-8}\cmidrule(lr){9-12}
Model & Task & CP & Length & Full & Suffix & In-place & LossSlice & Full & Suffix & In-place & LossSlice\\
\midrule
30B & Code & 8 & 32K & 9.79$\pm$0.51 & 10.23$\pm$0.44 & 7.47$\pm$0.52 & 6.90$\pm$0.55 & 59.8 & 59.8 & 59.8 & 59.8\\
30B & Code & 8 & 64K & 20.55$\pm$0.51 & 23.01$\pm$0.64 & 14.17$\pm$0.94 & 13.62$\pm$0.72 & 61.1 & 61.1 & 61.1 & 61.1\\
30B & Search & 8 & 32K & 9.85$\pm$0.39 & 10.84$\pm$0.54 & 7.09$\pm$0.74 & 6.97$\pm$0.71 & 59.8 & 59.8 & 59.8 & 59.8\\
30B & Search & 8 & 64K & 21.38$\pm$0.39 & 24.26$\pm$0.79 & 14.42$\pm$0.88 & 13.96$\pm$0.54 & 61.1 & 61.1 & 61.1 & 61.1\\
\addlinespace[2pt]
32B & Code & 8 & 32K & 21.69$\pm$0.32 & 23.36$\pm$0.13 & 18.18$\pm$0.84 & 16.89$\pm$0.65 & 53.5 & 53.6 & 53.5 & 53.5\\
32B & Code & 8 & 64K & 43.47$\pm$0.05 & 49.75$\pm$0.04 & 32.19$\pm$1.88 & 30.03$\pm$1.33 & 54.2 & 54.3 & 54.2 & 54.2\\
32B & Code & 16 & 64K & 31.80$\pm$0.39 & 35.09$\pm$0.03 & 26.47$\pm$0.99 & 24.52$\pm$0.64 & 31.1 & 31.1 & 31.1 & 31.1\\
32B & Code & 16 & 128K & 67.06$\pm$5.60 & 78.67$\pm$6.79 & 47.76$\pm$2.33 & 45.16$\pm$2.54 & 32.4 & 32.4 & 32.4 & 32.4\\
\addlinespace[2pt]
106B & Code & 8 & 32K & 35.95$\pm$1.10 & 37.95$\pm$0.98 & 30.30$\pm$1.10 & 29.18$\pm$1.11 & 63.9 & 63.9 & 63.9 & 63.9\\
106B & Code & 8 & 64K & 64.70$\pm$1.25 & 70.97$\pm$1.47 & 50.03$\pm$1.77 & 48.52$\pm$1.05 & 68.4 & 68.4 & 68.3 & 68.4\\
106B & Search & 8 & 64K & 68.38$\pm$0.51 & 76.66$\pm$0.89 & 51.56$\pm$2.72 & 49.54$\pm$1.68 & 68.4 & 68.4 & 68.4 & 68.4\\
106B & Search & 8 & 128K & 134.58$\pm$2.96 & 158.55$\pm$3.68 & 87.40$\pm$2.27 & 86.41$\pm$2.41 & 78.2 & 78.1 & 75.9 & 75.9\\
\midrule
\multicolumn{4}{l}{\textbf{Class II}} & \multicolumn{4}{c}{\textbf{Step time (s)}\metricDown} & \multicolumn{4}{c}{\textbf{Peak memory (GiB)}\metricDown}\\
\cmidrule(lr){5-8}\cmidrule(lr){9-12}
Model & Task & CP & Length & Full & Exact & B128 & B256 & Full & Exact & B128 & B256\\
\midrule
30B & Code & 8 & 32K & 10.63$\pm$0.67 & 10.43$\pm$0.63 & 8.24$\pm$0.59 & 8.77$\pm$0.74 & 60.1 & 60.1 & 60.1 & 60.1\\
30B & Code & 8 & 64K & 22.36$\pm$0.74 & 19.51$\pm$2.68 & 15.42$\pm$0.98 & 16.35$\pm$1.12 & 61.4 & 61.5 & 61.4 & 61.4\\
30B & Search & 8 & 32K & 11.03$\pm$0.54 & 11.15$\pm$0.48 & 8.07$\pm$0.50 & 8.59$\pm$0.51 & 60.1 & 60.1 & 60.1 & 60.1\\
30B & Search & 8 & 64K & 23.35$\pm$0.70 & 24.26$\pm$0.56 & 16.32$\pm$0.79 & 17.51$\pm$0.53 & 61.5 & 61.5 & 61.5 & 61.5\\
\addlinespace[2pt]
32B & Code & 8 & 32K & 23.32$\pm$0.63 & 23.21$\pm$0.95 & 18.64$\pm$1.04 & 19.63$\pm$1.26 & 53.8 & 53.9 & 53.9 & 53.9\\
32B & Code & 8 & 64K & 46.30$\pm$0.05 & 42.86$\pm$4.91 & 33.36$\pm$2.29 & 35.39$\pm$2.98 & 54.5 & 54.7 & 54.6 & 54.6\\
32B & Code & 16 & 64K & 35.61$\pm$0.23 & 33.50$\pm$3.12 & 27.07$\pm$1.39 & 28.44$\pm$1.81 & 31.2 & 31.2 & 31.2 & 31.2\\
32B & Code & 16 & 128K & 74.06$\pm$6.15 & 54.86$\pm$3.45 & 47.61$\pm$2.17 & 48.75$\pm$1.98 & 32.5 & 32.7 & 32.5 & 32.5\\
\addlinespace[2pt]
106B & Code & 8 & 32K & 37.23$\pm$0.70 & 37.16$\pm$1.13 & 32.65$\pm$0.97 & 32.97$\pm$1.95 & 64.0 & 64.0 & 64.0 & 64.0\\
106B & Code & 8 & 64K & 68.27$\pm$1.82 & 65.36$\pm$3.55 & 53.98$\pm$2.94 & 56.49$\pm$3.34 & 68.4 & 68.5 & 68.4 & 68.4\\
106B & Search & 8 & 64K & 72.39$\pm$1.90 & 74.86$\pm$1.98 & 55.78$\pm$1.67 & 58.93$\pm$1.86 & 68.5 & 68.5 & 68.5 & 68.5\\
106B & Search & 8 & 128K & 141.65$\pm$3.57 & 150.12$\pm$2.70 & 97.50$\pm$2.43 & 105.61$\pm$2.37 & 79.6 & 79.8 & 76.0 & 76.0\\
\bottomrule
\end{tabular*}}
\caption{\textbf{Absolute SFT costs for Table~\ref{tab:scaling_sft}.} Times give the mean and sample standard deviation of the five measured updates. Memory is the maximum allocated on any GPU across all seven steps. Each class uses its own Full reference.}
\label{tab:abs_scaling}
\end{table*}

Table~\ref{tab:scaling_ablation} adds Suffix, in-place slicing and the larger replay budget to Table~\ref{tab:scaling_sft}. We report wall time per optimizer update, including producer and reader computation, backward, communication and the optimizer step. The seven-step benchmarks use a common sequence of batches within each comparison. The first two steps warm up the runtime. Table~\ref{tab:abs_scaling} lists mean times and sample standard deviations for the remaining five. We calculate speedups from unrounded mean times. Peak allocated memory excludes unused allocator reservations.

For dense Qwen3-32B, a separate 32K run without context parallelism took 106.39 seconds per Full update and 73.52 with \LossSlice{} in Class~I. At 64K that configuration exceeded device memory. We therefore compare eight- and sixteen-way context parallelism at 64K and use sixteen-way parallelism at 128K.

\subsection{Frozen-rollout GRPO}
\label{app:frozen_rl}

\begin{table*}[!t]
\centering
{\footnotesize
\setlength{\tabcolsep}{3pt}
\renewcommand{\arraystretch}{1.12}
\begin{tabular*}{\textwidth}{@{\extracolsep{\fill}}llcccc@{}}
\toprule
\multicolumn{2}{l}{\textbf{Speedup}\metricUp} & \multicolumn{2}{c}{\textbf{Qwen3-30B-A3B}} & \multicolumn{2}{c}{\textbf{GLM-4.5-Air}}\\
\cmidrule(lr){3-4}\cmidrule(lr){5-6}
\textbf{Class} & \textbf{Method} & 32K & 64K & 32K & 64K \\
\midrule
I & \LossSlice{} & 1.34 / 1.27 / 1.22 & 1.26 / 1.22 / 1.23 & 1.32 / 1.26 / 1.27 & 1.30 / 1.29 / 1.27 \\
\midrule
II & Exact & 0.96 / 0.96 / 0.96 & 0.91 / 0.91 / 0.90 & 1.12 / 1.05 / 1.03 & 1.03 / 1.01 / 1.00 \\
 & B128 & 1.12 / 1.13 / 1.11 & 1.11 / 1.09 / 1.09 & 1.29 / 1.20 / 1.19 & 1.24 / 1.22 / 1.21 \\
 & B256 & 1.05 / 1.05 / 1.04 & 1.03 / 1.02 / 1.02 & 1.23 / 1.14 / 1.12 & 1.17 / 1.15 / 1.15 \\
\bottomrule
\end{tabular*}}
\caption{\textbf{Frozen-rollout learner speedup over Full.} Each cell lists the ratios for one, two and four policy updates per batch, in that order. The denominator includes both scoring passes and the indicated updates.}
\label{tab:frozen_rl}
\end{table*}

To separate learner throughput from online generation, we replay fixed SWE-smith trajectories. The old and reference policies each score the batch once. We then run $E$ updates on that batch. Table~\ref{tab:frozen_rl} compares the complete learner time, excluding rollout generation and validation. On 30B, the nominal 32K and 64K trajectory caps correspond to approximately 69.8K and 130.2K tokens per packed batch.

At 64K on the 106B Class~I model, we run four updates on a batch of 377,415 tokens across 24 GPUs. Full spends 57.30 seconds on scoring and 453.19 on updates. \LossSlice{} takes 43.00 and 358.47 seconds, respectively.

At 128K on 106B, we report the GPU-resident comparison for $E=1$. Class~I falls from 370.44 to 283.82 seconds and from 80.56 to 68.53~GiB per GPU. Class~II Full, Exact and B128 take 387.02, 397.71 and 315.33 seconds, with peaks of 81.26, 80.21 and 66.57~GiB. Additional updates at this length exceeded device capacity with the same optimizer placement.

\section{Training and Evaluation Protocols}
\label{app:gemma}

\subsection{Gemma fine-tuning}

We use FSDP2 with eight data-parallel workers, BF16 computation and FP32 master weights and reductions. We fine-tune all parameters with AdamW at a learning rate of $2\times10^{-6}$. The loss head projects only supervised positions in every method. We pack examples into sequences of at most 32,768 tokens, group packs of similar lengths across ranks and shuffle with seed 20261205. Each epoch has 8,136 search packs or 9,360 code packs. Within a task, every method sees identical packs, order and loss masks.

We train each method once per task for three epochs on a separate eight-GPU host. In post-run calibration, the step-time range within each native comparison was below 0.3\%. Including initialization, validation and export, \TightSpan{} and \LossSlice{} take 17.01 and 11.86 hours on search, and 18.40 and 13.73 hours on code. The same-host control in Figure~\ref{fig:reader_work}(b) uses five paired batches after two warmups.

We evaluate NLL on the same 174,794 supervised positions in held-out Nebius trajectories. NLL reaches its minimum after the first epoch in all six native runs. Table~\ref{tab:e2e_gemma} compares the final checkpoints at equal training budgets. For step $t$, let $a_{ti}$ be the reader positions retained on data-parallel GPU $i$ and $n_{ti}$ its total input positions. Figure~\ref{fig:reader_work}(a) averages two statistics over steps,
\[
  \frac{\sum_i a_{ti}}{\sum_i n_{ti}}
  \quad\text{and}\quad
  \max_i\frac{a_{ti}}{n_{ti}}.
\]
The first weights GPUs by input length. The second can select a different GPU at each step. Both measure fractions of positions. Section~\ref{sec:sparse_supervision} instead pools positions over the entire corpus.

\subsection{Supervision layouts and internal gaps}
\label{app:layout}

\begin{figure}[!t]
  \centering
  \includegraphics[width=\columnwidth]{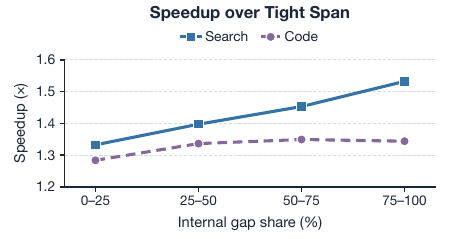}
  \caption{\textbf{Internal gaps over three epochs.} Each point divides total \TightSpan{} time by total \LossSlice{} time in one bin. Only nine search steps fall in the rightmost bin.}
  \label{fig:gap_bins}
\end{figure}

\paragraph{Measured steps.}
For each update, we divide the number of internal gap positions by the observed input length across all ranks. Figure~\ref{fig:gap_bins} groups steps by this fraction. On search, 2,172 of 3,051 steps fall in the 50--75\% bin, where \LossSlice{} reaches $1.45\times$. The $1.53\times$ rightmost point covers just nine steps. On code, speedup levels off near $1.34\times$. Time saved also depends on the distribution of reader work across GPUs and on the cost of dense producers.

\paragraph{Matched layouts.}
For Figure~\ref{fig:motivation}(b) we use a controlled 7.32B model with 16 producers and 16 readers. Each input ends at its last supervised position. Placing the same number of supervised positions at the end collapses all internal gaps. For the uniform layout we divide the supervised count among 32 spans and the total internal gap length among the 31 intervening gaps, preserving both endpoints. The strips illustrate these patterns. With $w=0$, speedups over the faster of Full and contiguous slicing are $1.00\times$, $1.65\times$ and $1.74\times$ in the order shown. With $w=128$, the last layout reaches $1.08\times$.

\paragraph{Long inputs.}
Figure~\ref{fig:motivation}(c) averages per-sequence fractions over nine OpenResearcher and 21 SWE-smith sequences. The 23 readers use a radius of 127. The preceding prompt accounts for 0.94 and 1.66 percentage points of the additional work on search and code, while internal gaps account for 65.83 and 36.92 points.

\subsection{Downstream evaluation}

\paragraph{Search.}
Each BrowseComp-Plus run allows up to 12 rounds of interaction. We perform exhaustive dense retrieval over 100,195 documents with Qwen3-Embedding-8B and grade the final response with a fixed Qwen3-32B judge using the official prompt. For Class~II we evaluate the four fine-tuned checkpoints with full history. We count one unparseable B128 judgment as incorrect among the 830 questions.

\paragraph{Code.}
We run SWE-bench Verified in isolated containers at temperature zero with a budget of 75 model calls per issue. \LossSlice{} and \TightSpan{} each resolve 48 issues, with 19 in common. When the call or context budget runs out, the harness submits the current patch. These submissions account for 40 of the 48 fixes with \LossSlice{} and 36 with \TightSpan{}. Empty patches and patches that fail to apply count as failures.

\begin{table*}[!b]
\centering
{\footnotesize
\setlength{\tabcolsep}{3pt}
\renewcommand{\arraystretch}{1.10}
\begin{tabular*}{\textwidth}{@{\extracolsep{\fill}}llllrrrr@{}}
\toprule
\textbf{Class} & \textbf{Task} & \textbf{Reference} & \textbf{Candidate} & Lost\metricDown & Gained\metricUp & Difference in points\metricUp & $p$\\
\midrule
I & Search & Full & \LossSlice{} & 70 & 70 & $0.00\;[-2.80,2.80]$ & 1.000\\
 & Search & \TightSpan{} & \LossSlice{} & 83 & 85 & $+0.24\;[-2.82,3.30]$ & 0.939\\
 & Code & Full & \LossSlice{} & 18 & 31 & $+2.60\;[-0.14,5.34]$ & 0.085\\
 & Code & \TightSpan{} & \LossSlice{} & 29 & 29 & $0.00\;[-2.99,2.99]$ & 1.000\\
\midrule
II & Search & Exact & B128 & 82 & 73 & $-1.08\;[-4.03,1.86]$ & 0.521\\
 & Search & Exact & B32 & 70 & 79 & $+1.08\;[-1.80,3.97]$ & 0.512\\
 & Search & Exact & B0 & 78 & 92 & $+1.69\;[-1.39,4.77]$ & 0.319\\
\bottomrule
\end{tabular*}}
\caption{\textbf{Paired downstream comparisons.} Lost and Gained count items solved only by the reference and only by the candidate. Differences give candidate minus reference in percentage points with paired 95\% intervals.}
\label{tab:paired}
\end{table*}

\paragraph{Uncertainty.}
Table~\ref{tab:paired} uses a two-sided exact McNemar test on discordant items. The $p$-values are unadjusted. For each fixed checkpoint pair, we compute intervals from the sample standard error of the paired differences across test items.

\subsection{Online GRPO}
\label{app:bcp830}

\begin{figure*}[!t]
  \centering
  \includegraphics[width=\textwidth]{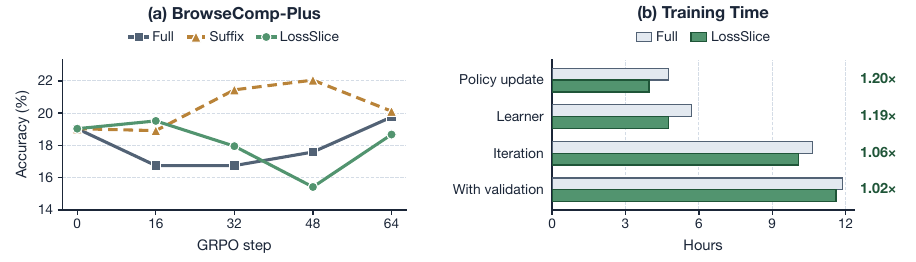}
  \caption{\textbf{Online GRPO on Gemma-4-E4B.} \textbf{(a)} All policies start from the same search checkpoint. \textbf{(b)} Cumulative time on the same host over steps 21--64. Successive rows add policy scoring, rollout waiting and synchronization, then validation. Ratios compare Full with \LossSlice{}.}
  \label{fig:online_grpo}
\end{figure*}

\begin{table*}[!t]
\centering
{\footnotesize
\setlength{\tabcolsep}{2.8pt}
\renewcommand{\arraystretch}{1.10}
\begin{tabular*}{\textwidth}{@{\extracolsep{\fill}}r*{3}{rrrr}@{}}
\toprule
 & \multicolumn{4}{c}{\textbf{Full}} & \multicolumn{4}{c}{\textbf{Suffix}} & \multicolumn{4}{c}{\textbf{\LossSlice{}}} \\
\cmidrule(lr){2-5}\cmidrule(lr){6-9}\cmidrule(lr){10-13}
Step & Correct\metricUp & Hours\metricDown & $\rho$ & KL & Correct\metricUp & Hours\metricDown & $\rho$ & KL & Correct\metricUp & Hours\metricDown & $\rho$ & KL \\
\midrule
16 & 139 & 6.17 & 14.6\% & .012 & 157 & 5.94 & 14.4\% & .013 & 162 & 5.64 & 14.8\% & .011 \\
32 & 139 & 10.90 & 22.6\% & .045 & 178 & 10.38 & 21.8\% & .040 & 149 & 10.01 & 23.1\% & .040 \\
48 & 146 & 15.00 & 32.3\% & .126 & 183 & 14.22 & 27.7\% & .109 & 128 & 14.00 & 27.1\% & .150 \\
64 & 164 & 19.12 & 36.4\% & .356 & 167 & 18.18 & 27.5\% & .222 & 155 & 18.14 & 32.0\% & .523 \\
\bottomrule
\end{tabular*}}
\caption{\textbf{Online GRPO checkpoints.} Correct counts answers on the fixed 830-question evaluation. Hours accumulate from the beginning of each run. The supervised fraction $\rho$ and policy KL to the reference are measured at each checkpoint.}
\label{tab:app_grpo_panels}
\end{table*}

We use a learning rate of $10^{-6}$. Table~\ref{tab:app_grpo_panels} tracks all three policies from a common checkpoint that answers 158 of 830 questions correctly. These cumulative times span different hosts. Figure~\ref{fig:online_grpo}(b) restricts the timing comparison to the 44 matched steps on one host, covering 5,632 trajectories per policy. Each policy samples its own trajectories. For \LossSlice{}, the supervised fraction grows from 14.8\% at step~16 to 32.0\% at step~64. Full and \LossSlice{} spend 4.75 and 3.97 hours on policy updates and 0.94 and 0.80 hours on scoring, respectively. Waiting for rollouts takes 4.80 hours under Full (45\% of iteration time) and 5.13 under \LossSlice{} (51\%). Including evaluation adds another 1.21 and 1.54 hours.

\subsection{Local writeback and replay}
\label{app:replay}

\paragraph{Gradient diagnostic.}
We choose four trajectories per task and take the first post-tool prediction with at least 1,024 positions of preceding history. Let $g_j$ be the gradient of that prediction's negative log likelihood with respect to the producer state $j$ positions earlier. Figure~\ref{fig:local_writeback}(a) averages the norm relative to the current position in non-overlapping bins of 16. For the tail statistic we instead calculate
\[
  F(b) = \frac{\sum_{j=b+1}^{1024} \|g_j\|^2}
                   {\sum_{j=1}^{1024} \|g_j\|^2}
\]
for each trajectory, then average. In a single backward pass, the gradient at the producer output includes both paths. The gradient at the reader input isolates local writeback because the shared KV bypasses this input. We normalize the two gradients separately. On the same predictions, we also sum local attention weights over offsets 65--127 and average across heads, reader layers, and trajectories (29.7\%). At $b=128$ the local fraction ranges from 0.44\% to 1.47\%. At $b=256$ its mean falls to 0.0052\%, while the all-path mean remains 11.65\%.

\begin{table*}[!t]
\centering
{\footnotesize
\setlength{\tabcolsep}{4pt}
\begin{tabular*}{\textwidth}{@{\extracolsep{\fill}}lrrrrrr@{}}
\toprule
& \multicolumn{3}{c}{\textbf{Search}} & \multicolumn{3}{c}{\textbf{Code}}\\
\cmidrule(lr){2-4}\cmidrule(lr){5-7}
Budget & Time (s)\metricDown & KL\metricDown & Top-1 change\metricDown & Time (s)\metricDown & KL\metricDown & Top-1 change\metricDown\\
\midrule
Exact & 469.6 & 0.00000 & 0.0\% & 439.9 & 0.00000 & 0.0\%\\
B0 & 339.4 & 0.24470 & 28.3\% & 347.7 & 0.16145 & 41.3\%\\
B16 & 331.1 & 0.08325 & 20.6\% & 339.6 & 0.05299 & 28.1\%\\
B32 & 322.5 & 0.04086 & 15.1\% & 344.2 & 0.03110 & 21.1\%\\
B64 & 329.1 & 0.01666 & 9.5\% & 344.3 & 0.01574 & 14.4\%\\
B128 & 341.1 & 0.00372 & 4.7\% & 362.1 & 0.00466 & 9.2\%\\
B256 & 360.9 & 0.00181 & 3.3\% & 373.8 & 0.00326 & 7.6\%\\
B512 & 396.1 & 0.00206 & 3.7\% & 402.8 & 0.00274 & 6.4\%\\
\bottomrule
\end{tabular*}}
\caption{\textbf{Replay budgets on controlled Qwen3-30B-A3B.} Seconds sum 50 training steps under each budget. Prediction metrics use fixed Exact weights and the first four supervised positions after each tool return. Top-1 change counts disagreements with exact inference.}
\label{tab:replay_probe}
\end{table*}

\begin{table*}[!t]
\centering
{\footnotesize
\setlength{\tabcolsep}{4pt}
\begin{tabular*}{\textwidth}{@{\extracolsep{\fill}}lrrrrrr@{}}
\toprule
& \multicolumn{3}{c}{\textbf{Search}} & \multicolumn{3}{c}{\textbf{Code}}\\
\cmidrule(lr){2-4}\cmidrule(lr){5-7}
Offset & Positions & KL (B0)\metricDown & KL (B128)\metricDown & Positions & KL (B0)\metricDown & KL (B128)\metricDown\\
\midrule
1 & 245 & 0.71491 & 0.00542 & 229 & 0.15335 & 0.00217\\
2 & 245 & 0.04397 & 0.00155 & 229 & 0.17010 & 0.00542\\
3 & 245 & 0.09069 & 0.00188 & 229 & 0.18307 & 0.00692\\
4 & 245 & 0.12922 & 0.00601 & 229 & 0.13926 & 0.00412\\
5--8 & 980 & 0.10502 & 0.00663 & 916 & 0.12153 & 0.00517\\
9--16 & 1,960 & 0.09076 & 0.00651 & 1,804 & 0.07821 & 0.00413\\
17--32 & 3,920 & 0.06401 & 0.00529 & 3,556 & 0.05601 & 0.00388\\
33--64 & 6,267 & 0.04340 & 0.00491 & 4,736 & 0.03925 & 0.00401\\
$>64$ & 16,528 & 0.01132 & 0.00430 & 26,549 & 0.00719 & 0.00368\\
\bottomrule
\end{tabular*}}
\caption{\textbf{KL by offset after tool returns.} Offset one is the first supervised prediction. Counts vary because the assistant turns differ in length. Each row uses the same weights and reference as Table~\ref{tab:replay_probe}.}
\label{tab:offsets}
\end{table*}

\paragraph{Controlled Qwen3.}
We run each of the eight settings once per task for 50 steps. Each task has eight held-out trajectories disjoint from training. We measure $D_{\mathrm{KL}}(p_{\mathrm{exact}}\Vert p_B)$ in nats on 245 search and 229 code tool returns. Table~\ref{tab:replay_probe} keeps the step-50 Exact weights fixed for the KL comparison. At initialization B128 reduces the same post-tool KL relative to B0 by 94.9\% on search and 92.6\% on code, and both reductions grow after training. Because the response template fixes the first two search labels, restricting the step-50 comparison to positions three and four in Table~\ref{tab:offsets} still shows a 96.4\% KL reduction under B128 relative to B0.

\paragraph{Controlled Gemma.}
With a local radius of $w = 127$ in 15 readers, B128 reduces the mean fraction of active reader positions from 44.5\% under Exact to 15.3\%. All budgets keep the same producer computation and supervised positions.

For Table~\ref{tab:analysis_replay}, we use 3,392 predictions from 848 tool returns across 16 held-out trajectories. Let $p_{a,b}$ denote the distribution after training with budget $a$ and evaluating with budget $b$. Truncation KL compares $p_{B,\infty}$ to $p_{B,B}$. Training KL compares $p_{\infty,\infty}$ to $p_{B,\infty}$. The first distribution supplies the expectation in each case. With full history, post-tool NLL is 3.063 for Exact, 3.058 for B128, 3.081 for B32 and 3.116 for B0.

\paragraph{Layer-wise slicing at fixed input.}
To isolate the savings from shrinking the active set inside the reader stack, we hold the reader-boundary input rows fixed and compare a flat schedule that updates all boundary rows in every reader against our layer-wise schedule on five paired 64K search batches (after two warmups) on controlled Qwen3-30B-A3B. Under Exact, layer-wise slicing removes 18.6\% of reader updates and reduces mean step time from 21.51 to 20.00 seconds ($1.08\times$). Under B128 ($w=127$), by Equation~\eqref{eq:active_rows} the first 22 of 24 readers each update 128 positions in any gap of length $g \ge 128$ while the last two update 127 and zero, bounding the maximum possible reduction below $129 / (24 \times 128) \approx 4.2\%$ even before counting supervised positions. In practice, layer-wise shrinking removes 1.9\% of updates (13.05 versus 13.21 seconds per step), whereas reusing identical row indices once $d w \ge B$ preserves the exact same active sets and lowers mean step time from 13.24 to 13.08 seconds in a paired check.

\section{Prefix Sharing and Repeated Layers}
\label{app:ablations}

\subsection{Prefix sharing}
\label{app:prefix}

A group of $G$ trajectories can share a producer prefix before the first branch. After the trajectories diverge, each has its own tool observations. \LossSlice{} can still skip reader updates on those observations. Table~\ref{tab:app_prefix} measures the combination on Qwen3-30B-A3B. With eight trajectories, prefix sharing on top of \LossSlice{} reduces peak allocation by 6.52~GiB and time by 1.32 seconds. With four or sixteen trajectories, peak memory falls but time rises slightly.

\begin{table*}[!t]
\centering
{\footnotesize
\setlength{\tabcolsep}{3pt}
\begin{tabular*}{\textwidth}{@{\extracolsep{\fill}}lrrrrrr@{}}
\toprule
& \multicolumn{2}{c}{\textbf{Class I, $G=4$}} & \multicolumn{2}{c}{\textbf{Class I, $G=8$}} & \multicolumn{2}{c}{\textbf{Class II, $G=16$}}\\
\cmidrule(lr){2-3}\cmidrule(lr){4-5}\cmidrule(lr){6-7}
Method & Time (s)\metricDown & Memory (GiB)\metricDown & Time (s)\metricDown & Memory (GiB)\metricDown & Time (s)\metricDown & Memory (GiB)\metricDown\\
\midrule
Full & 34.11 & 66.52 & 67.91 & 76.93 & 208.49 & 65.45 \\
\SharePrefix{} & 35.20 & 64.51 & 68.37 & 73.26 & 209.37 & 62.93\\
\LossSlice{} & 23.09 & 66.52 & 45.73 & 76.94 & 197.90 & 58.60\\
Both & 23.54 & 64.51 & 44.41 & 70.42 & 199.76 & 55.73\\
\bottomrule
\end{tabular*}}
\caption{\textbf{Combining prefix sharing and slicing.} Columns show step time and peak allocated memory per GPU. The group of sixteen uses host-resident optimizer moments throughout. Comparisons are within each column pair.}
\label{tab:app_prefix}
\end{table*}

\subsection{Adding depth}
\label{app:loops}

We reuse the same block weights across passes. For a producer loop, each pass updates the entire sequence before the readers begin; for a reader loop, all passes consume the same producer KV. In the presence of local writeback, we trace dependencies across all passes before slicing. We run two warmup steps and pair the next ten Gemma batches or five Qwen3 batches across pass counts. Figure~\ref{fig:loop_cost} in Section~\ref{sec:loops} uses the within-batch difference between three passes and one divided by two, reporting the mean and sample standard deviation across batches.

\begin{table*}[!t]
\centering
{\footnotesize
\setlength{\tabcolsep}{3pt}
\begin{tabular*}{\textwidth}{@{\extracolsep{\fill}}ccccc@{}}
\toprule
 &  & \multicolumn{3}{c}{\textbf{Step time (s)}\metricDown}\\
\cmidrule(lr){3-5}
\textbf{Producer passes} & \textbf{Reader passes} & \textbf{Full} & \textbf{\TightSpan{}} & \textbf{\LossSlice{}}\\
\midrule
1 & 1 & $20.68\pm0.22$ & $20.40\pm0.27$ & $13.86\pm0.58$\\
2 & 1 & $31.47\pm0.25$ & $31.68\pm0.16$ & $24.85\pm0.64$\\
3 & 1 & $43.16\pm0.39$ & $42.78\pm0.28$ & $36.17\pm0.68$\\
1 & 2 & $28.84\pm0.50$ & $28.34\pm0.25$ & $15.06\pm0.98$\\
1 & 3 & $37.00\pm0.75$ & $36.45\pm0.38$ & $16.33\pm1.11$\\
\bottomrule
\end{tabular*}}
\caption{\textbf{Repeating Gemma blocks on 32K search inputs.} Each entry gives mean step time and sample standard deviation in seconds over ten timed batches. A pass reuses the weights of all 24 producers or all 18 readers.}
\label{tab:gemma_loops}
\end{table*}

Table~\ref{tab:gemma_loops} shows the effect on full step time. When the number of reader passes triples, the speedup over \TightSpan{} grows from $1.47\times$ to $2.23\times$. Peak allocation rises from 39.63 to 47.37~GiB for Full and stays at 37.83~GiB for \LossSlice{}. Tripling the producer passes instead reduces the speedup to $1.18\times$.

\begin{table*}[!t]
\centering
{\footnotesize
\setlength{\tabcolsep}{2.6pt}
\begin{tabular*}{\textwidth}{@{\extracolsep{\fill}}llccc@{}}
\toprule
 &  & \multicolumn{3}{c}{\textbf{Extra time per pass (s)}\metricDown}\\
\cmidrule(lr){3-5}
\textbf{Block} & \textbf{Method} & \textbf{Code 32K} & \textbf{Search 32K} & \textbf{Search 64K}\\
\midrule
Producer & Full & $3.29\pm0.56$ & $3.46\pm0.66$ & $8.03\pm0.45$\\
 & \LossSlice{} & $3.21\pm0.40$ & $3.38\pm0.42$ & $7.94\pm0.49$\\
\midrule
Read-only reader & Full & $3.83\pm0.30$ & $3.61\pm0.55$ & $8.53\pm0.27$\\
 & \LossSlice{} & $1.76\pm0.56$ & $1.54\pm0.29$ & $2.82\pm0.73$\\
\midrule
Writeback reader & Full & $4.41\pm0.34$ & $4.31\pm0.27$ & $9.58\pm0.33$\\
 & Exact & $5.53\pm0.30$ & $5.44\pm0.25$ & $12.95\pm0.24$\\
 & B128 & $2.88\pm0.43$ & $2.50\pm0.19$ & $4.68\pm0.61$\\
\bottomrule
\end{tabular*}}
\caption{\textbf{Qwen3-30B-A3B marginal cost.} Each cell gives added seconds per pass and sample standard deviation over five matched batches. Each repeated block contains 24 layers. Full uses the topology of the corresponding block.}
\label{tab:qwen_loops}
\end{table*}

On Qwen3-30B-A3B, the producer, read-only reader and local reader each span 24 layers. Table~\ref{tab:qwen_loops} shows that read-only passes incur the lowest marginal cost in all three settings. With 64K local attention, the active fraction grows from 81\% to 94\% between one and three reader passes. For the 64K local reader, three passes take 37.80 seconds under Full, 45.76 under Exact and 22.58 under B128.

\paragraph{Holding supervision fixed.}
For each of five other search examples we pair a 32K suffix with a longer input that restores the preceding context. The paired inputs have identical labels, supervised positions relative to the suffix and up to 128 positions of local history per span. They average 5,200 supervised positions. Table~\ref{tab:fixed_loop} reports the increase for an additional reader pass. Shared attention reads a longer cache. Longer context can also change hidden states and expert routing.

\begin{table*}[!t]
\centering
\begin{minipage}{0.84\textwidth}
\centering
{\footnotesize
\setlength{\tabcolsep}{3pt}
\begin{tabular*}{\linewidth}{@{\extracolsep{\fill}}lccc@{}}
\toprule
 & \multicolumn{3}{c}{\textbf{Extra time per pass (s)}\metricDown}\\
\cmidrule(lr){2-4}
\textbf{Reader} & \textbf{32K} & \textbf{64K} & \textbf{Paired increase}\\
\midrule
Read-only & 1.79 & 2.58 & $0.79\pm0.21$\\
Local, B128 & 2.64 & 3.69 & $1.04\pm0.56$\\
\bottomrule
\end{tabular*}}
\caption{\textbf{Longer history at fixed supervision.} Mean seconds per extra pass on Qwen3-30B-A3B. The final column gives the mean and sample standard deviation of the within-pair differences.}
\label{tab:fixed_loop}
\end{minipage}
\end{table*}

\paragraph{Finite precision under repeated execution.}
On the first 64K search batch with three read-only passes, the relative BF16 gradient difference from Full was 16.57\% for \LossSlice{} and 0.63\% for a Full repeat. A separate diagnostic kept all rows but changed their distribution across eight GPUs. Repartitioning alone gave a 22.42\% difference on 65,526 positions. Adding two masked positions at the end made the two full layouts identical and reduced the difference to 0.58\%. On that padded input, sliced execution still differed by 16.68\%.

\section{Native DeepSeek-V4.1-Flash Experiments}
\label{app:ds41}

\begin{figure*}[t]
  \centering
  \includegraphics[width=\textwidth]{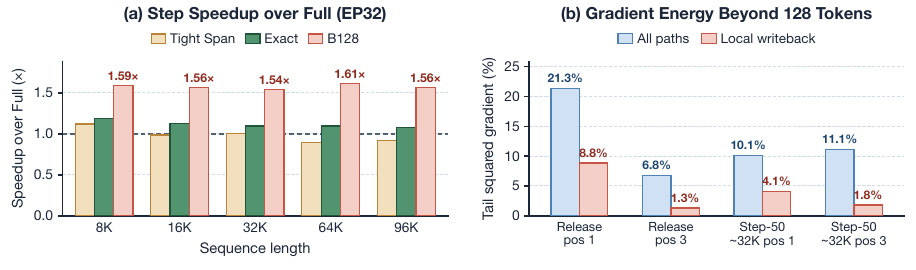}
  \caption{\textbf{Native DeepSeek-V4.1-Flash across lengths and gradient paths.} \textbf{(a)} Steady-state speedup over Full under canonical EP32 rotated runs from 8K to 96K. \textbf{(b)} Squared gradient share beyond 128 tokens across 16 held-out 32K trajectories; the local share is strictly lower than the all-path share on 16/16 trajectories in all four settings.}
  \label{fig:app_ds41_native}
\end{figure*}

\subsection{Protocol and fixed-shape gradient control}
\label{app:ds41_protocol}

We run the native 40-layer DeepSeek-V4.1-Flash-1214 language backbone (552B backbone plus 196B row-sharded Engram; 20 producer layers and 20 Class~II reader layers with local window 128, $w=127$, and 384 routed experts per layer, 6 active) on eight 8-GPU nodes (64 RTX PRO 6000D GPUs) in NeMo AutoModel (Torch 2.13, TileLang 0.1.12). Base parameters are frozen in BF16 and rank-8 LoRA adapters (2,126,643,200 trainable parameters in FP32 master weights) are attached to attention queries, local KV projections, output projections, and routed expert projections. All methods share identical kernels, original routing, and supervised-only vocabulary projections, with execution order rotated on every batch. For the 32K main comparison (Table~\ref{tab:ds41_native}), we train two epochs over 100 OpenResearcher trajectories (4 trajectories/step, 50 updates total; 48 steady updates after two warmups) and evaluate full-history NLL on 16 disjoint held-out trajectories (78,972 supervised positions, 494 tool returns). Including warmup, Full takes 495.45 seconds and B128 takes 320.39 seconds (saving 175.06 seconds).

\begin{table}[!t]
\centering
{\scriptsize
\setlength{\tabcolsep}{2.4pt}
\renewcommand{\arraystretch}{1.08}
\begin{tabular*}{\linewidth}{@{\extracolsep{\fill}}llrr@{}}
\toprule
\textbf{Run} & \textbf{Variant vs.\ Full} & \textbf{Post-tool KL}\metricDown & \textbf{Rel.\ grad diff}\metricDown\\
\midrule
Dynamic & Full repeat & 0 & 0.00530\\
Dynamic & Exact & 0.000219 & 0.12230\\
Dynamic & B128 & 0.002744 & 0.51406\\
\midrule
Fixed-shape & Full repeat & 0 & 0.00540\\
Fixed-shape & Exact (shared + experts) & 0 & 0.00576\\
Fixed-shape & B128 (shared + experts) & 0.002551 & 0.16288\\
\bottomrule
\end{tabular*}}
\caption{\textbf{Fixed-shape gradient check on native DeepSeek-V4.1-Flash (8K, 64 GPUs).} Relative $L_2$ difference across all 2.13B LoRA gradients and post-tool KL over 216 predictions. Aligning shared projection and per-expert matrix shapes restores Exact to KL $= 0$ and cosine similarity $0.999983$, matching the Full repeat floor.}
\label{tab:app_ds41_grad}
\end{table}

Table~\ref{tab:app_ds41_grad} isolates numerical differences in BF16 MoE execution on eight 8K trajectories. Changing GEMM batch shapes in BF16 alters floating-point rounding and discrete expert routing, even when appending eight masked rows to Full. Padding shared projections and per-expert buffers to matched shapes (without restoring discarded attention edges) reduces every intermediate tensor difference across all 20 readers to 0 and brings Exact LoRA gradients to $0.576\%$ relative $L_2$ difference (cosine $0.999983$), matching Full's $0.540\%$ repeat floor, whereas B128 retains genuine truncation signal ($16.29\%$ gradient difference, KL $0.002551$). All timing measurements use unpadded dynamic execution.

\subsection{Length ranges and parallelism sweeps}
\label{app:ds41_sweep}

\begin{table*}[!t]
\centering
{\scriptsize
\setlength{\tabcolsep}{3.0pt}
\renewcommand{\arraystretch}{1.08}
\begin{tabular*}{\textwidth}{@{\extracolsep{\fill}}lrrrrrrrr@{}}
\toprule
 & \multicolumn{4}{c}{\textbf{B128 vs.\ Full}} & \multicolumn{3}{c}{\textbf{Exact vs.\ Full}} & \textbf{Peak tok/s}\\
\cmidrule(lr){2-5}\cmidrule(lr){6-8}\cmidrule(lr){9-9}
\textbf{Length} & Runs & Per-step range & Run total range & Faster & Per-step range & Run total range & Faster & B128 / Full\\
\midrule
8K & 3 & $1.08$--$2.22\times$ & $1.21$--$1.66\times$ & 12/12 & $0.90$--$1.59\times$ & $0.98$--$1.19\times$ & 8/12 & $1.46\times$\\
16K & 2 & $1.43$--$1.69\times$ & $1.56$--$1.59\times$ & 8/8 & $1.05$--$1.32\times$ & $1.12$--$1.15\times$ & 8/8 & $1.56\times$\\
32K & 8 & $1.24$--$2.15\times$ & $1.48$--$1.72\times$ & 82/82 & $0.95$--$1.36\times$ & $1.02$--$1.19\times$ & 67/70 & $1.54\times$\\
64K & 1 & $1.57$--$1.64\times$ & $1.61\times$ & 4/4 & $1.04$--$1.18\times$ & $1.10\times$ & 4/4 & $1.61\times$\\
96K & 1 & $1.50$--$1.63\times$ & $1.56\times$ & 4/4 & $0.91$--$1.26\times$ & $1.08\times$ & 3/4 & $1.56\times$\\
\bottomrule
\end{tabular*}}
\caption{\textbf{Rotated steady-state speedup ranges on native DeepSeek-V4.1-Flash (8K--96K, 64 GPUs).} Across 15 rotated runs (110 paired steady steps), B128 outperforms Full on 110/110 steps. The final column divides the highest steady input-token throughput achieved by B128 by the highest achieved by Full across parallel configurations at each length.}
\label{tab:app_ds41_ranges}
\end{table*}

\begin{table*}[!t]
\centering
{\scriptsize
\setlength{\tabcolsep}{2.8pt}
\renewcommand{\arraystretch}{1.08}
\begin{tabular*}{\textwidth}{@{\extracolsep{\fill}}lrrrrrrrr@{}}
\toprule
 & \multicolumn{4}{c}{\textbf{EP32 (two 32-GPU expert replicas)}} & \multicolumn{4}{c}{\textbf{EP64 (one 64-GPU expert group)}}\\
\cmidrule(lr){2-5}\cmidrule(lr){6-9}
\textbf{Length} & Full s & B128 s & Spd.\metricUp & GiB (F / B128) & Full s & B128 s & Spd.\metricUp & GiB (F / B128)\\
\midrule
8K (CP8, 8 seq) & 5.68 & 3.57 & $1.59\times$ & 61.2 / 59.3 & 8.50 & 5.12 & $1.66\times$ & 48.0 / 44.8\\
16K (CP8, 8 seq) & 9.53 & 6.10 & $1.56\times$ & 67.6 / 63.6 & 14.45 & 9.08 & $1.59\times$ & 56.8 / 51.1\\
32K (CP16, 4 seq) & 10.59 & 6.62 & $1.60\times$ & 67.8 / 63.8 & 16.58 & 9.89 & $1.68\times$ & 57.2 / 53.7\\
\bottomrule
\end{tabular*}}
\caption{\textbf{Matched EP32 versus EP64 sweep on native DeepSeek-V4.1-Flash.} Four steady updates per run after two warmups on identical inputs. EP32 achieves lower wall time at all three lengths, whereas EP64 cuts peak memory by 10.1--14.4~GiB per GPU. B128 cuts upper-layer cross-node expert dispatch by $\sim$74\% under both layouts (e.g., 11.81M to 3.07M pairs at 32K EP32; 13.77M to 3.58M at 32K EP64).}
\label{tab:app_ds41_ep}
\end{table*}

Tables~\ref{tab:app_ds41_ranges} and~\ref{tab:app_ds41_ep} and Figure~\ref{fig:app_ds41_native}(a) summarize the 8K--96K and parallel sweeps.
In the 32K main run, B128 retains consistent speedups on both the fastest Full quartile ($1.498\times$) and slowest Full quartile ($1.573\times$), and leave-one-batch-group-out estimates stay within $1.538\times$--$1.549\times$.
Holding the global batch fixed at eight 32K trajectories under EP32 (six steady updates), CP8 (1 micro-step) runs in 21.70s Full / 13.90s B128 ($1.56\times$, 70.6 vs.\ 66.6~GiB) while CP16 (2 micro-steps) runs in 24.58s Full / 14.26s B128 ($1.72\times$, 64.5 vs.\ 62.5~GiB), giving CP16 4.15~GiB extra headroom for 0.35s per B128 step.

\subsection{Native gradient separation, post-training fidelity, and crossover}
\label{app:ds41_fidelity}

\begin{table*}[!t]
\centering
{\scriptsize
\setlength{\tabcolsep}{2.6pt}
\renewcommand{\arraystretch}{1.08}
\begin{tabular*}{\textwidth}{@{\extracolsep{\fill}}lrrrrrrrrrrr@{}}
\toprule
 & \multicolumn{5}{c}{\textbf{Independent 50-step checkpoints}} & \multicolumn{6}{c}{\textbf{Crossover self-truncation KL (eval budget)}\metricDown}\\
\cmidrule(lr){2-6}\cmidrule(lr){7-12}
\textbf{Trained} & Full NLL & Own NLL & Trunc.\ KL & vs.\ Full & vs.\ Exact & Full & B0 & B64 & B128 & B256 & B512\\
\midrule
Full & 0.63802 & 0.63802 & 0.00000 & 0.00000 & --- & 0 & 0.08137 & 0.00802 & 0.00458 & 0.00256 & 0.00106\\
\TightSpan{} & 0.63804 & 0.63800 & 0.00015 & 0.00245 & 0.00252 & --- & --- & --- & --- & --- & ---\\
Exact & 0.63788 & 0.63791 & 0.00015 & 0.00244 & 0.00000 & 0 & 0.08052 & 0.00820 & 0.00457 & 0.00250 & 0.00108\\
\rowcolor{ReplayRow}
B128 & 0.63799 & 0.63805 & 0.00252 & 0.00289 & 0.00286 & 0 & 0.07540 & 0.00526 & \textbf{0.00252} & 0.00128 & 0.00063\\
B256 & 0.63807 & 0.63803 & 0.00140 & 0.00260 & 0.00273 & 0 & 0.07660 & 0.00567 & 0.00279 & \textbf{0.00140} & 0.00066\\
B0 & 0.63859 & 0.63945 & 0.06157 & 0.00654 & 0.00630 & 0 & \textbf{0.06157} & 0.00494 & 0.00248 & 0.00125 & 0.00058\\
\bottomrule
\end{tabular*}}
\caption{\textbf{Post-training fidelity and crossover evaluation on native DeepSeek-V4.1-Flash (16 held-out 32K trajectories).} Left: NLL over all 78,972 supervised positions and KL over 1,976 first-4 post-tool predictions (same-checkpoint truncation KL and full-history training KL against Full and Exact). Right: each trained checkpoint evaluated across budgets against its own full-history predictions (bold marks matched training and evaluation budget).}
\label{tab:app_ds41_fidelity}
\end{table*}

\paragraph{Gradient paths.}
We probe the first and third predictions after a tool return on each of 16 held-out 32K trajectories. We normalize each path's squared gradient norm over the preceding 1,024 positions before averaging across trajectories.
At early returns (positions 2,082--2,925), the shares beyond 128 positions at release are 8.84\% for local writeback and 21.32\% for all paths at the first prediction. At the third prediction the shares are 1.33\% and 6.80\%.
After 50 Exact updates, the corresponding pairs are 6.67\% and 14.91\% at the first prediction and 0.77\% and 2.71\% at the third.
For the last eligible return (first query at positions 31,686--32,656), the step-50 shares are 4.10\% and 10.09\% at the first prediction and 1.83\% and 11.11\% at the third. In each comparison the local share is smaller on all 16 trajectories.

\paragraph{Prediction fidelity after training.}
Table~\ref{tab:app_ds41_fidelity} separates the effect of changing execution at fixed weights from that of training with different budgets. Evaluating each checkpoint with its own training budget, we find that mean truncation KL falls from 0.06157 for B0 to 0.00252 for B128, a factor of $24.5$. With full history restored, training KL relative to Exact falls from 0.00630 to 0.00286, close to the 0.00244 divergence between independently trained Full and Exact checkpoints. Both measures improve on all 16 trajectories.

\paragraph{Adaptation to bounded replay.}
We run Full, Exact, B0, B128 and B256 checkpoints with the same B128 replay budget. Relative to each checkpoint's own full-history predictions, the B128-trained model has 44.9\% lower KL than the Exact-trained model (0.00252 versus 0.00457), with the same ordering on all 16 trajectories.
The B0-trained model appears equally insensitive to truncation by this measure (0.00248).

A common reference reveals a difference between these models. Relative to the Exact checkpoint's full-history predictions, the B0-trained model has a KL of 0.00834, nearly twice the B128-trained model's 0.00424. The latter is 7.3\% below the Exact-trained model's 0.00457 under B128 execution, with lower KL on 11 of 16 trajectories. The common reference thus distinguishes robustness to truncation from fidelity to full-history training.

\end{document}